\RequirePackage{fix-cm}
\documentclass{article}
\usepackage{iclr2027_conference,times}
\usepackage[T1]{fontenc}
\usepackage{microtype}
\usepackage{xurl}
\usepackage{xcolor}
\usepackage{amsmath,amssymb,booktabs,graphicx,tabularx,array}
\usepackage{flafter,placeins,wrapfig}
\usepackage[bottom]{footmisc}
\usepackage{enumitem,algorithm,algpseudocode}
\usepackage[hidelinks]{hyperref}
\usepackage{etoc}

\setlist[itemize]{leftmargin=*,topsep=2pt plus 2pt,itemsep=2pt plus 2pt,parsep=0pt,partopsep=0pt}
\newcolumntype{Y}{>{\raggedright\arraybackslash}X}
\newcolumntype{L}[1]{>{\raggedright\arraybackslash}p{#1}}
\newcolumntype{R}[1]{>{\raggedleft\arraybackslash}p{#1}}
\newcolumntype{C}[1]{>{\centering\arraybackslash}p{#1}}
\newcommand{\tablefont}{\fontsize{9}{11.75}\selectfont}
\newcommand{\ch}[1]{{\fontsize{8.5}{9.5}\selectfont#1}}
\definecolor{panelshade}{rgb}{0.886,0.953,0.992}
\newcommand{\panelheading}[1]{\par\noindent{\setlength{\fboxsep}{1.25pt}\colorbox{panelshade}{\makebox[\dimexpr\linewidth-2\fboxsep\relax][l]{\strut\textbf{#1}}}}\par\vspace{2pt}}
\title{NFL-World: A Multimodal World Model for Understanding American Football Plays}
\author{Haisen Kang$^{1,*}$, Chen Xu$^{1,*}$, Michael J. Lopez$^{2}$, Ronald Yurko$^{1}$, Chenyan Xiong$^{1}$\\
$^{1}$Carnegie Mellon University \quad $^{2}$National Football League\\
$^{*}$Equal contribution}
\iclrfinalcopy

\begin{document}
\etocdepthtag.toc{mtchapter}
\maketitle
\lhead{Preprint.}

\begin{abstract}

We introduce NFL-World, a multimodal world model for American football that learns compact, predictive game-state representations from synchronized video and player tracking. NFL-World first learns modality-specific representations through temporal prediction and compresses them into latent tokens. It then interleaves these tokens in a causal transformer trained to predict successive modality representations, integrating player interactions and visual context into a shared predictive state. Experiments show that NFL-World achieves the best overall performance among the evaluated methods in play classification, similar-play retrieval, and player-motion forecasting. Further analyses show that video complements tracking to improve tactical understanding, retrieval, and long-horizon forecasting, and that compression substantially reduces fusion computation without sacrificing play-understanding performance.
\end{abstract}

\section{Introduction}
\label{sec:introduction}

\begin{wrapfigure}{R}{1.95in}
  \centering
  \includegraphics[width=\linewidth]{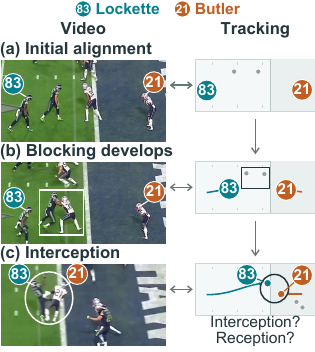}
  \caption{Seattle's final offensive play in Super Bowl XLIX: Butler intercepts the pass intended for Lockette.}
  \label{fig:play-dynamics}
\end{wrapfigure}
American football is the most popular sport to watch in the US~\citep{jones2024football}, and analytics plays a big role in how teams evaluate and improve their game. At the heart of this research is understanding how a play unfolds, since knowing what happened in a game helps teams to analyze how player motion and positioning lead to the very outcome, either good or bad~\citep{nfloperations_technology}. These analyses are becoming possible for statistical and machine learning models given the increasingly rich data sources, specifically, video data and tracking data. Tracking captures the geometric movements of every player and the ball, while video adds visual cues about how they act and interact.

Existing work in football analytics has used video to recognize offensive formations~\citep{atmosukarto2013formation} and tracking data to identify defensive coverage~\citep{dutta2019coverage}, predict tackle locations, and estimate player movements~\citep{ranasaria2025attention,ohkawa2026presentation}. However, most of these methods learn representations for a single task from a single modality. This is limited since training for an individual task will produce representations that could hardly transfer across tasks, and using a single modality would omit the unique and complementary information from the other.

For example, understanding the interception in Figure~\ref{fig:play-dynamics} requires following how routes, blocking, and defensive responses unfold together to produce the outcome. Tracking describes these evolving movements. Video helps distinguish a catch from an interception and provides cues about players' actions and intent that may help anticipate what happens next. The central challenge is therefore to learn one representation from both modalities that captures the current game state and how it evolves, so that it supports both tactical understanding and motion forecasting.

A multimodal world model is a perfect fit for this challenge. According to \citet{ha2018worldmodels}, \citet{lecun2022path}, and \citet{assran2025vjepa2}, a world model is defined as a model that learns a compact state of its environment and predicts how that state evolves. In football, the environment, or state, is the play we observe through synchronized tracking and video. To predict the next state, the representation not only has to serve as a good prediction prior for motion forecasting, but it also has to keep track of the movements and interactions that decide what happens next, which makes it also a good source of tactical understanding.

We propose NFL-World, a multimodal world model that combines learned token compression with causal multimodal prediction to learn compact predictive states from synchronized tracking and video. Following the joint-embedding predictive architecture framework~\citep{assran2023ijepa,bardes2024vjepa}, we train the model in two stages:
\begin{itemize}
\item \textbf{Stage~1: Modality-specific compression.} We learn compact latent tokens within each modality through temporal prediction. This provides pretrained representations for fusion while keeping its token budget small.
\item \textbf{Stage~2: Causal multimodal fusion.} We freeze the modality encoders and compressors and train a causal transformer on the interleaved tokens. The transformer predicts current-window video representations from tracking and past context, and next-window tracking representations from the combined multimodal context.
\end{itemize}

We evaluate NFL-World on data from the 2025 NFL season using three tasks. (1) Play classification identifies tactical attributes and outcomes, such as formations, defensive coverage, and pass completion, (2) similar-play retrieval finds plays with similar offensive or defensive structure, and (3) player-motion forecasting predicts player trajectories over the following second and, through autoregressive rollout, over longer horizons. NFL-World achieves the best overall performance among the evaluated methods across these three tasks, supporting the use of its learned states for both play understanding and prediction.

Beyond overall task performance, our experiments provide three empirical insights. (1) Fusion improves over the tracking-only model on most classification tasks, such as contested catches and run-pass options. It also helps defensive retrieval and long-horizon forecasting, suggesting video provides cues about players' actions that tracking geometry omits. (2) Our compression experiments suggest that compression not only improves fusion-training efficiency but also suppresses redundant detail, which makes the retained structure easier to predict. (3) The compact autoregressive model appears to be data-limited, given that each increase in training data improves performance.

Our contributions are threefold:
\begin{itemize}
    \item We propose \textbf{NFL-World}, a multimodal world model that learns shared predictive game states from synchronized tracking and video through cross-modal and temporal prediction.
    \item We show that \textbf{token compression substantially reduces fusion-training computation}, while further analysis indicates that representation quality is maintained or improved.
    \item We demonstrate the \textbf{best overall performance among the evaluated methods} across play classification, similar-play retrieval, and player-motion forecasting, and show that \textbf{video complements tracking to improve play understanding, tactical retrieval, and long-horizon forecasting}.
\end{itemize}

\section{Related Work}
\label{sec:related-work}

\paragraph{Football analytics.} Research on American football has mostly focused on task-specific methods using a single modality. For instance, tracking-based approaches work on identifying defensive coverage~\citep{dutta2019coverage}, estimating within-play value~\citep{yurko2019goingdeep}, predicting tackle locations~\citep{ranasaria2025attention}, and forecasting player trajectories~\citep{ohkawa2026presentation}. Video-based approaches, on the other hand, include methods like recognizing offensive formations from game videos~\citep{atmosukarto2013formation}. These approaches typically model tracking or video separately, which leaves the complementary information uncombined. The same holds for general sports models. Sports-Traj~\citep{xu2025sportstraj} and JointDiff~\citep{capellera2026jointdiff} model multi-agent trajectories, and SoccerMaster~\citep{yang2026soccermaster} learns from video. In soccer, TrajSV combines video-derived trajectories with visual features through contrastive learning~\citep{wang2025trajsv}. However, its evaluations focus on understanding observed events rather than forecasting future player motion. This leaves open how to learn a shared predictive state from synchronized tracking and video that supports both play understanding and forecasting, which is the focus of NFL-World.

\paragraph{Multimodal prediction.} We build on multimodal prediction, which uses complementary observations to learn representations for understanding and generation. Two recent examples are MJEPA, which predicts features within and across audio and video~\citep{teotia2026mjepa}, and Epona, which jointly predicts driving video and ego trajectories~\citep{zhang2025epona}. Football poses a different problem: it pairs the joint configuration of many interacting players with shared third-person video. Tracking explicitly describes individual players, whereas video presents their actions together in a less structured scene. By comparison, an ego trajectory describes only a single agent, and pairing audio with video is quite unlike pairing tracking with video. To address this mismatch, NFL-World first applies modality-specific encoding and compression and then uses predictive fusion to connect player geometry with the shared visual context.

\paragraph{World models.} World models provide a basis for predicting how scenes evolve, and existing ones vary largely in how they treat control and in their prediction targets. Specifically, Dreamer and Motus learn how dynamics evolve, given an action from the agent~\citep{hafner2023dreamerv3,bi2025motus}. In football, however, there are no annotations for the controls behind player movements, and having them inferred from evidence we have is extremely difficult. This leads to actionless world models like V-JEPA, which learns through bidirectional masked feature prediction~\citep{bardes2024vjepa}. However, adapting it to forecasting would mean giving up this bidirectionality for leakage prevention. Other world models like Cosmos perform well at generating future videos~\citep{nvidia2025cosmos}, which is unnecessary and not the task football is interested in. NFL-World learns directly from observed tracking and video through causal interleaved prediction of compact latent states, requiring neither explicit control inputs nor future-frame reconstruction.

\section{Method}
\label{sec:method}

\begin{figure}[!t]
    \centering
    \includegraphics[width=1\linewidth,trim=0 2.5bp 0 6.2bp,clip]{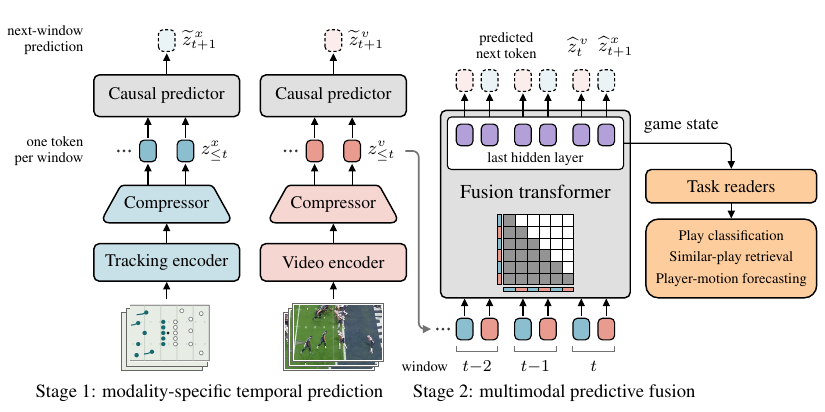}
    \caption{\textbf{NFL-World architecture and staged learning.} Encoders represent tracking and video. Compressors reduce each modality to compact tokens, pretrained by next-window prediction (Stage~1). Interleaved causal fusion predicts current video and next-window tracking (Stage~2), and the hidden states of its last layer form the game state used by the task readers. Dashed tokens are predictions. The figure shows one token per window for each modality, and token budgets vary by task.}
    \label{fig:architecture}
\end{figure}

In this section, we present the problem formulation and describe NFL-World's architecture and training objectives. Figure~\ref{fig:architecture} summarizes the architecture and two-stage training procedure.

\subsection{Problem formulation}
\label{sec:observations}

For each football play \(p\), we represent it as a sequence of synchronized video and tracking observations, \(p=\{(v_t,x_t)\}_{t=1}^{T_p}\), where \(t\) indexes one-second windows and \(T_p\) is the number of windows in the play. Here, \(v_t\) denotes the video clip for window \(t\), while \(x_t\) contains the corresponding tracking measurements for all players and the ball. From these observations, we aim to learn a multimodal state \(s_t=F_\theta(v_{\leq t},x_{\leq t})\) that summarizes the observed play history and supports prediction of subsequent player motion. We learn this state through cross-modal and temporal prediction without using downstream task labels. We evaluate the resulting states on three tasks: play classification, similar-play retrieval, and player-motion forecasting.

\subsection{Our Method: NFL-World}
\label{sec:modality_encoders}

\paragraph{Overall framework.}
Given the video and tracking history of a play, NFL-World computes the game state in three steps:
\begin{equation}
    s_t = F_{\theta}(v_{\leq t},x_{\leq t})
        = \left[T_f \circ C \circ E\right]
          (v_{\leq t},x_{\leq t})_t.
    \label{eq:overall_forward}
\end{equation}
The encoders $E$ process each modality separately, the compressors $C$ summarize the resulting features into a few latent tokens, and the fusion transformer $T_f$ causally fuses the interleaved tokens across modalities and time. The subscript $t$ takes the outputs at the current window.

\paragraph{Modality-specific encoding $E$.}
We first extract features $h_t^m$ from each modality $m\in\{x,v\}$, using that modality's observations up to window $t$.
Here, $h_t^m$ represents modality-specific features before
multimodal fusion.
\begin{itemize}
\item For tracking, we project each entity's measurements within a window into a token and add identity, temporal, and spatial embeddings. The tracking encoder $E_x$ uses block-causal attention to capture interactions among entities in the current and preceding windows, while maintaining consistent entity slots across time.
\item For video, a football-adapted V-JEPA~2.1 encoder~\citep{murlabadia2026vjepa21} extracts spatiotemporal patch features. It processes each clip independently, using bidirectional attention only within the observed window.
\end{itemize}

\paragraph{Token compression $C$.}
To support efficient processing of the history states, we compress each modality's features into latent token blocks $z_t^m = C_m(h_t^m)$, $m\in\{x,v\}$.
Each compressor uses learned queries and summarizes features through cross-attention~\citep{jaegle2021perceiver}.
These compressed token blocks serve two roles: inputs to multimodal fusion and targets for predictive learning.
For tasks requiring player correspondence, we retain the individual tracking features by bypassing tracking compression.\footnote{Each of the 23 entity tokens already summarizes one entity's ten frames in the window, so ``bypassing'' means only that these tokens are not merged further.}

\paragraph{Causal multimodal fusion $T_f$.}
\label{sec:causal_fusion}
We arrange the latent blocks into one interleaved sequence,
\[
\mathbf{z}_{\leq t}=(z_1^x,z_1^v,\ldots,z_t^x,z_t^v).
\]
The fusion transformer projects the blocks to a common width through modality-specific input adapters and attends over the sequence causally:
\begin{equation}
    s_t^m=[T_f(\mathbf{z}_{\leq t})]_{(t,m)},
    \qquad s_t=[s_t^x;s_t^v].
    \label{eq:causal_state}
\end{equation}
The output $s_t^x$ at the tracking block of window $t$ has seen the current tracking and all earlier windows. The output $s_t^v$ at the video block has also seen the current video. The game state $s_t$ joins the two along the token dimension.

\subsection{Objective Optimization}
\label{sec:representation_learning}

\paragraph{Overall training.}
We train NFL-World in two stages, both in latent space and without reconstructing raw observations or using downstream task labels. In Stage~1, we train each modality by temporal prediction with $\mathcal L_m$. In Stage~2, we freeze the modality branches and train the fusion transformer by multimodal prediction with $\mathcal L_f$, so fusion builds on predictive modality representations while its inputs and targets stay fixed. Algorithm~\ref{alg:staged_learning} summarizes the training procedure.

\begin{algorithm}[!t]
\caption{Staged predictive learning of NFL-World}
\label{alg:staged_learning}
\small
\begin{algorithmic}[1]
\Require Synchronized tracking and video; football-adapted video encoder.
\Statex \textbf{Stage 1: Modality-specific temporal prediction}
\State Initialize EMA copies of the trainable encoders and compressors \textit{(video encoder frozen)}.
\For{each modality $m\in\{x,v\}$, repeating over minibatches}
    \State Compute online tokens $z_t^m$ and detached EMA targets $\bar z_{t+1}^m$.
    \State Predict $\widetilde z_{t+1}^m=Q_m(z_{\leq t}^m)$ and compute the corresponding term of $\mathcal L_m$.
    \State Update the modality's trainable parameters, including its predictor.
    \State Update its EMA encoder/compressor copies.
\EndFor
\Statex \textbf{Stage 2: Multimodal predictive fusion}
\State Freeze the trained modality encoders and compressors.
\For{each paired minibatch}
    \State Compute and interleave $\mathbf z=(z_1^x,z_1^v,\ldots,z_{T_p}^x,z_{T_p}^v)$, and keep the original tokens as targets.
    \State Apply modality dropout to a conditioning copy of $\mathbf z$.
    \State Apply $T_f$ with causal attention between modality blocks to obtain $s_t^x,s_t^v$.
    \State Predict $\widehat z_t^v=P_v(s_t^x)$ and $\widehat z_{t+1}^x=P_x(s_t^v)$.
    \State Minimize $\mathcal L_f$, updating fusion, input adapters, learned null tokens, and prediction heads.
\EndFor
\end{algorithmic}
\end{algorithm}

\paragraph{Modality-specific prediction loss $\mathcal L_m$.}
For each modality, we train a causal predictor $Q_m$ that reads the tokens observed so far and predicts the next window's tokens, $\widetilde z_{t+1}^{m}=Q_m(z_{\leq t}^{m})$. The targets $\bar z_{t+1}^{m}$ come from an exponential-moving-average (EMA) branch:
\begin{equation}
    \mathcal L_m=
    \operatorname{MAE}\!\left(
    \widetilde z_{t+1}^{x},\operatorname{sg}(\bar z_{t+1}^{x})\right)
    +
    \operatorname{MAE}_{\mathrm{norm}}\!\left(
    \widetilde z_{t+1}^{v},\operatorname{sg}(\bar z_{t+1}^{v})\right),
    \label{eq:modality_pretraining}
\end{equation}
where $\operatorname{sg}$ is the stop-gradient and $\mathrm{norm}$ normalizes each predicted and target token across feature channels. The reason for using an EMA branch is that it changes more slowly than the online branch, which gives a stable prediction target for preventing representation collapse~\citep{grill2020byol,assran2023ijepa}. Additionally, we also make sure targets use observations only up to their window, so as to keep them causal.\looseness=-1

\paragraph{Multimodal prediction loss $\mathcal L_f$.}
On top of these representations, we train the fusion network to predict successive blocks in the interleaved sequence: $\widehat z_t^v=P_v(s_t^x)$ and $\widehat z_{t+1}^x=P_x(s_t^v)$, where $P_v$ and $P_x$ are modality-specific prediction heads. The first prediction estimates current video from tracking and prior multimodal history, and the second predicts next-window tracking after incorporating current video. Together, these complementary objectives encourage cross-modal correspondence and temporal prediction:
\begin{equation}
    \mathcal L_f=
    \operatorname{MSE}_{\mathrm{norm}}\!\left(
    \widehat z_t^v,\operatorname{sg}(z_t^v)\right)
    +
    \operatorname{MSE}_{\mathrm{norm}}\!\left(
    \widehat z_{t+1}^x,\operatorname{sg}(z_{t+1}^x)\right).
    \label{eq:fusion_loss}
\end{equation}
In this stage, we take both the observed conditioning tokens and the fixed targets from the frozen modality branches. To keep the fusion transformer from relying on a single modality, we apply modality dropout~\citep{neverova2016moddrop}, occasionally replacing one conditioning stream with learned null tokens while keeping the original targets. During training, we never feed predictions back as conditioning inputs, but at evaluation we can roll the model out autoregressively by feeding its predicted tracking tokens back as inputs. We average the losses over valid windows and count next-window terms only where a subsequent window exists. Appendix~\ref{app:method} gives further implementation details, including the EMA updates.\looseness=-1

\section{Experiments}
\label{sec:experiments}

In this section, we evaluate the quality of NFL-World's game-state representations and its ability to learn play dynamics. We first compare downstream performance with baselines (\textbf{RQ1}) and examine component robustness (\textbf{RQ2}). We then analyze how modality fusion, compression, and data/model scaling affect performance in \textbf{RQ3--RQ5}, respectively.

\subsection{Experimental setup}
\label{sec:experiment-setup}
\label{sec:task_readers}

\paragraph{Dataset.} We work with tracking, synchronized sideline video, and play annotations from the 2025 NFL season. The 270 games are split by game into 242 training, 14 validation, and 14 test games, so the three splits hold approximately 16.7k, 916, and 966 plays. For tracking, we have all 22 players and the ball at 10\,Hz, with field coordinates, speed, acceleration, movement direction, and body orientation. The labels we evaluate on, such as pass completion, defensive coverage, and player routes, come from play-by-play records and charting annotations, and Appendix~\ref{app:labels} gives their definitions and sources.

\paragraph{Evaluation protocol.} Each task uses a reader, a small network trained on top of the learned representations. Reader training, metric definitions, task weights, and the similarity rubric are in Appendix~\ref{app:evaluation}.\looseness=-1
\begin{itemize}
\item \textbf{Play classification.} An attentive reader with one learned query per task predicts eleven tactical attributes and outcomes. The modality encoders stay frozen, and the compressors and fusion trunk are lightly tuned with the reader.\footnote{For the frozen-representation results, see Appendix~\ref{app:classification}.} We report macro-F1 for each task and a weighted overall score in which pass length and pass location count half.
\item \textbf{Similar-play retrieval.} A late-interaction reader~\citep{khattab2020colbert} with Sinkhorn player matching~\citep{cuturi2013sinkhorn} ranks the database plays for each query play. We score the ranking against an annotation-derived similarity rubric with nDCG~\citep{jarvelin2002cumulated} and Precision at ranks 1 and 10. Precision counts only matches in the highest rubric grade, and nDCG also credits partial matches.
\item \textbf{Player-motion forecasting.} A coordinate reader predicts each player's position after the observation cutoff. We report coordinate RMSE in yards over valid player frames, excluding the ball, for each of the first four seconds. Four seconds is the last full second the direct baselines predict. Beyond the first second, we roll the model forward autoregressively and replace all video after the cutoff with the learned null token (Appendix~\ref{app:forecasting}).
\end{itemize}

\paragraph{Baselines.} We compare NFL-World with task-specific methods and with general video foundation models. Appendix~\ref{app:baselines} gives the preprocessing and fitting details of every baseline.
\begin{itemize}
\item \textbf{Play classification.} The tracking baselines are BDB, adapted from the winning solution of the NFL Big Data Bowl 2026 prediction competition~\citep{ohkawa2026presentation}, and STT, the Sports Tracking Transformer~\citep{ranasaria2025attention}. The vision-language baselines are the InternViT encoder of InternVL2.5~\citep{chen2024internvl25} and Qwen3-VL-2B~\citep{bai2025qwen3vl}. The world-model baselines are V-JEPA~2.1~\citep{murlabadia2026vjepa21}, Cosmos-Predict2.5-2B~\citep{nvidia2025cosmospredict25}, and the Wan2.2-5B video backbone of Motus~\citep{bi2025motus}. We also report a majority-class predictor. BDB and the video baselines are read by attentive readers on frozen features, and STT follows its own end-to-end supervised recipe.
\item \textbf{Similar-play retrieval.} We compare with Chalkboarding~\citep{sha2016chalkboarding}, which retrieves plays by aligning player trajectories, with play2vec~\citep{wang2019play2vec}, which learns representations of trajectory sequences, and with random ranking. We also train our late-interaction reader on raw tracking features, which separates the contribution of the representation from that of the reader.
\item \textbf{Player-motion forecasting.} We compare with BDB, STT, constant-velocity extrapolation, and coordinate heads fitted to frozen features of Qwen3-VL-2B, InternVL3.5-2B~\citep{wang2025internvl35}, the public V-JEPA~2.1, Cosmos-Predict2.5-2B, and Motus. We also train Sports-Traj~\citep{xu2025sportstraj} on our data. The video heads read features from two observed seconds, with no frames after the forecast cutoff and one head per future second. BDB, STT, and Sports-Traj predict all horizons directly.\looseness=-1
\end{itemize}

\paragraph{Implementation.} We use a football-adapted V-JEPA~2.1 ViT-B/16 video encoder and a six-layer fusion transformer of width 512. For classification, each modality is compressed to one token per second. Retrieval and forecasting keep one tracking token for each player and the ball, plus one video token per second, to preserve player correspondence. Checkpoints and downstream readers are selected by validation performance. Training and reader details are in Appendices~\ref{app:method} and~\ref{app:evaluation}.

\begin{table}[!t]
\centering
\caption{Downstream performance on held-out test games. (a) Classification macro-F1 (\%) for each task and the weighted overall score. (b) Similar-play retrieval. (c) Player-motion forecasting as coordinate RMSE in yards, where lower is better. We mark the best result in bold and abbreviate formation as Form., pass completion as Pass comp., run-pass option as RPO, and quarterback outside the pocket as Out pocket.
}
\label{tab:downstream-results}
\label{tab:classification}
\label{tab:retrieval}
\label{tab:forecast}
\begingroup
\tablefont
\setlength{\tabcolsep}{0pt}
\panelheading{(a) Play classification}
\begin{tabular}{@{}L{\dimexpr\linewidth-299pt\relax}@{\hspace{4pt}}*{3}{C{21.5pt}}@{\hspace{7pt}}*{3}{C{21.5pt}}@{\hspace{7pt}}*{4}{C{21.5pt}}C{28pt}@{\hspace{7pt}}R{31pt}@{}}
\toprule
& \multicolumn{3}{c}{\ch{Tactical attributes}} & \multicolumn{3}{c}{\ch{Passing attributes}} & \multicolumn{5}{c}{\ch{Outcomes and contact}} & \\
\cmidrule(lr){2-4}\cmidrule(lr){5-7}\cmidrule(lr){8-12}
Method & \ch{Form.} & \ch{\shortstack{Man/\\zone}} & \ch{RPO} & \ch{\shortstack{Pass\\len.}} & \ch{\shortstack{Pass\\loc.}} & \ch{\shortstack{Out\\\makebox[0pt]{pocket}}} & \ch{\shortstack{Pass\\comp.}} & \ch{Sack} & \ch{\shortstack{QB\\hit}} & \ch{\shortstack{Cont.\\catch}} & \ch{Penalty} & \ch{\textbf{Overall}} \\
\midrule
Majority & 40.7 & 38.7 & 48.5 & 43.8 & 19.3 & 46.6 & 36.8 & 47.9 & 44.7 & 45.9 & 49.7 & 43.09 \\
\addlinespace[2pt]
BDB & 99.6 & 80.2 & 76.2 & \textbf{92.0} & 88.3 & 89.0 & 90.1 & 85.8 & \textbf{88.0} & \textbf{65.9} & 51.5 & 81.65 \\
STT & 98.8 & 81.2 & 76.5 & 90.5 & 84.4 & 88.8 & \textbf{93.7} & 85.7 & 77.2 & 45.7 & 49.6 & 78.46 \\
\midrule[0.3pt]
InternVL2.5 (InternViT) & 94.6 & 72.6 & 57.5 & 76.8 & 50.0 & 69.1 & 70.8 & 62.0 & 63.3 & 50.3 & 49.7 & 65.33 \\
Qwen3-VL-2B & 92.7 & 74.6 & 61.2 & 77.4 & 52.3 & 73.3 & 76.9 & 65.0 & 68.1 & 57.8 & 46.2 & 68.07 \\
\midrule[0.3pt]
V-JEPA 2.1 (public ViT-B) & 95.6 & 73.5 & 68.9 & 83.3 & 77.6 & 73.8 & 77.8 & 70.8 & 65.0 & 48.1 & 49.7 & 70.36 \\
Cosmos-Predict2.5-2B & 90.0 & 74.1 & 64.8 & 83.9 & 74.8 & 73.4 & 75.8 & 66.1 & 63.2 & 53.8 & 43.8 & 68.44 \\
Motus (Wan2.2-5B video) & 88.6 & 67.8 & 62.5 & 79.7 & 76.6 & 69.0 & 71.2 & 64.9 & 62.1 & 51.9 & 46.3 & 66.25 \\
\midrule
\textbf{NFL-World} & \textbf{99.9} & \textbf{83.5} & \textbf{80.5} & 91.7 & \textbf{91.5} & \textbf{89.9} & 89.1 & \textbf{96.6} & 85.7 & 65.0 & \textbf{52.9} & \textbf{83.47} \\
\bottomrule
\end{tabular}
\par\vspace{2pt}
\panelheading{(b) Similar-play retrieval}
\begin{tabular}{@{}L{\dimexpr\linewidth-275pt\relax}@{\hspace{5pt}}*{2}{R{30pt}}@{\hspace{7pt}}*{2}{R{30pt}}@{\hspace{16pt}}*{2}{R{30pt}}@{\hspace{7pt}}*{2}{R{30pt}}@{}}
\toprule
& \multicolumn{4}{c}{Defense} & \multicolumn{4}{c}{Offense}\\
\cmidrule(lr){2-5}\cmidrule(lr){6-9}
& \multicolumn{2}{c}{nDCG} & \multicolumn{2}{c}{Precision} & \multicolumn{2}{c}{nDCG} & \multicolumn{2}{c}{Precision}\\
\cmidrule(lr){2-3}\cmidrule(lr){4-5}\cmidrule(lr){6-7}\cmidrule(lr){8-9}
Method & @1 & @10 & @1 & @10 & @1 & @10 & @1 & @10\\
\midrule
Random & .078 & .085 & .004 & .004 & .053 & .054 & .005 & .005 \\
play2vec & .083 & .092 & .003 & .006 & .077 & .073 & .012 & .007 \\
Chalkboarding & .331 & .309 & .069 & .049 & .302 & .258 & .167 & .101 \\
Raw tracking: late interaction & .216 & .201 & .052 & .032 & .308 & .277 & .152 & .110 \\
\midrule
\textbf{NFL-World: late interaction} & \textbf{.553} & \textbf{.515} & \textbf{.395} & \textbf{.309} & \textbf{.497} & \textbf{.448} & \textbf{.324} & \textbf{.235} \\
\bottomrule
\end{tabular}
\par\vspace{2pt}
\panelheading{(c) Player-motion forecasting}
\begin{tabular}{@{}C{32.5pt}C{35pt}*{2}{C{24pt}}C{29.5pt}C{49.5pt}C{44.5pt}C{48pt}C{51.75pt}C{32.5pt}C{\dimexpr\linewidth-371.25pt\relax}@{}}
\toprule
Horizon & \shortstack{Constant\\velocity} & BDB & STT & \shortstack{Sports-\\Traj} & \textbf{NFL-World} & \shortstack{Qwen3-VL\\2B} & \shortstack{InternVL3.5\\2B} & \shortstack{V-JEPA 2.1\\public ViT-B} & \shortstack{Cosmos\\Predict\\2.5-2B} & Motus\\
\midrule
1 s & .3786 & .2517 & .325 & 1.454 & \textbf{.1685} & .333 & .332 & .334 & .323 & .326 \\
2 s & 1.640 & \textbf{.830} & 1.179 & 2.250 & .854 & 1.379 & 1.412 & 1.365 & 1.385 & 1.393 \\
3 s & 3.344 & 1.955 & 2.371 & 3.783 & \textbf{1.943} & 2.786 & 2.740 & 2.723 & 2.758 & 2.773 \\
4 s & 4.954 & 3.223 & 3.603 & 5.051 & \textbf{3.143} & 3.999 & 4.048 & 3.997 & 4.018 & 4.039 \\
\bottomrule
\end{tabular}
\endgroup
\end{table}

\subsection{RQ1: How well does NFL-World perform on downstream tasks?}
\label{sec:main-results}

NFL-World's compact predictive states support both play understanding and forecasting (Table~\ref{tab:downstream-results}), and we highlight three findings below.

\begin{itemize}
\item \textbf{NFL-World classifies plays best overall.} It reaches the highest weighted macro-F1, and its gains cover tactical attributes as well as play outcomes (Table~\ref{tab:classification}a). Since NFL-World also outperforms the tracking, video, and vision-language baselines, we take this as a sign that compact multimodal states capture information useful across different football-understanding tasks.
\item \textbf{NFL-World retrieves the most similar plays on both offense and defense.} Its late-interaction reader achieves the highest scores for offense and defense, ahead of all baselines (Table~\ref{tab:retrieval}b). The same reader trained on raw tracking stays far behind, so the gain comes from the representation rather than from the reader. These results suggest that NFL-World's representation geometry captures tactical relationships that a player-level matching reader can recover.
\item \textbf{NFL-World forecasts player motion best at every horizon but one.} At the next second, its error is about a third lower than that of BDB, the strongest baseline, and its lead over the other baselines grows with the horizon (Table~\ref{tab:forecast}c). The one exception is BDB at two seconds. A coordinate reader trained on the frozen states can therefore recover motion over the next second and beyond from states learned through latent prediction.\footnote{We also fit a forecasting reader on the public Football-U dataset used by Sports-Traj, keeping NFL-World frozen (Appendix~\ref{app:football-u}).}
\end{itemize}
Together, these results show that one set of learned states serves classification, retrieval, and forecasting.\looseness=-1

\subsection{RQ2: How do fusion architecture and training choices affect representation quality?}
\label{sec:robustness}
\label{sec:robustness-fusion}
\label{sec:robustness-training}

\begin{figure}[!t]
\centering
\includegraphics[width=1\linewidth,trim=0 4.5bp 0 2.5bp,clip]{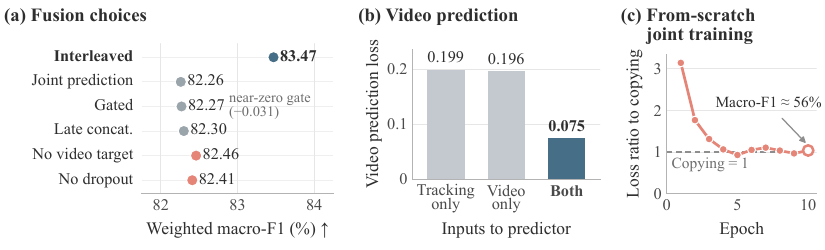}
\caption{\textbf{Fusion design and training diagnostics.} (a) Classification macro-F1 by fusion design and training removal. (b) Video-prediction loss during training with tracking, video, or both as input. (c) Prediction loss relative to copying the current latent in from-scratch joint training, with the final macro-F1 annotated.}
\label{fig:robustness}
\end{figure}

\paragraph{Fusion architecture.} Interleaved predictive fusion gives the strongest classification among the fusion designs we compare (Figure~\ref{fig:robustness}a). All designs build on the same pretrained modality representations. \textbf{Joint prediction} combines the current modalities to predict both next-window representations. \textbf{Gated cross-attention}, as in Flamingo~\citep{alayrac2022flamingo}, lets tracking tokens query video, and a learned tanh gate scales the update added to the tracking state. The near-zero pretrained gate suggests that this variant degrades to a tracking-only model. \textbf{Late concatenation} joins the modality tokens directly in the classification reader. These comparisons favor interleaved predictive exchange among the evaluated fusion designs.

\paragraph{Fusion training recipe.} We next examine how the training recipe supports predictive multimodal representations.
\begin{itemize}
\item \textbf{Cross-modal prediction and regularization.} Removing the video-prediction target reduces classification performance (Figure~\ref{fig:robustness}a). With the same trained predictor, combining tracking and video history produces substantially lower video-prediction loss than either input alone (Figure~\ref{fig:robustness}b), showing video-target prediction as a way to encourage the learned state to incorporate complementary multimodal information. Removing \textbf{modality dropout} also reduces classification performance, supporting its role as an additional regularizer.
\item \textbf{Staged learning.} In a separate from-scratch experiment, we jointly optimize the modality encoders, compressors, and fusion model without first training each modality individually. These results motivate staged training: joint end-to-end learning yields weak classification performance and no sustained advantage over copying the current latent representation unchanged as the next-window prediction (Figure~\ref{fig:robustness}c).\looseness=-1
\end{itemize}
Architecture definitions, training settings, and predictive diagnostics are detailed in Appendix~\ref{app:robustness}.

\subsection{RQ3: Does multimodal fusion help, and why?}
\label{sec:analysis-fusion}
\begin{figure}[!b]
\centering
\includegraphics[width=1\linewidth,trim=0 1bp 0 1bp,clip]{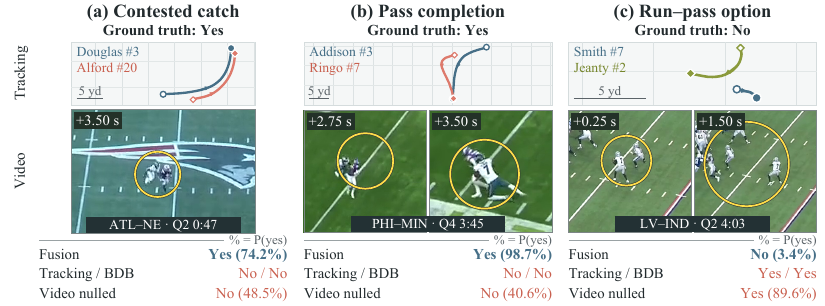}
\caption{\textbf{Case studies of complementary observations.} We show the ground-truth labels above each panel and give predicted probabilities as percentages. Open markers show where trajectories start, filled markers show where they end, and circles highlight interactions rather than model attention. Times are relative to the snap, and Tracking is the tracking-only model.}
\label{fig:qualitative-fusion}
\end{figure}

Fusion improves over tracking alone in classification, retrieval, and long-horizon motion forecasting (Table~\ref{tab:modality-analysis}).\footnote{Additional classification results and protocol: Appendix~\ref{app:pretraining-seeds}, Table~\ref{tab:lightly-tuned-three-seed}. Multi-seed rollout results and 95\% confidence intervals: Appendix~\ref{app:rollout-control}, Table~\ref{tab:rollout-five-seed}.} We compare the fusion model with two counterparts. The tracking-only model is the Stage~1 tracking model without fusion. The video-nulled model is the same fusion model with every video token replaced by the learned null token.
\begin{itemize}
\item \textbf{Fusion helps classification and retrieval.} It scores best on classification and on both offensive and defensive retrieval, with larger gains for defense (Table~\ref{tab:modality-analysis}a,b).
\item \textbf{Fusion helps long-horizon forecasting.} In rollout, it improves over the tracking-only model from three seconds onward, as visual cues about players' actions and intent matter more at longer horizons (Table~\ref{tab:modality-analysis}c). Nulling the observed video increases error at every horizon, and the difference is statistically significant at each (Appendix~\ref{app:rollout-control}).
\end{itemize}
Figure~\ref{fig:qualitative-fusion} shows plays where visual evidence changes the prediction.

\begin{table}[!t]
\centering
\caption{Contribution of modality fusion. (a) Overall task performance in the main run, best in bold. (b) Per-task F1 differences in percentage points, gains for fusion in bold. (c) Mean rollout RMSE differences over five reader seeds, in yards (negative favors fusion). Abbreviations follow Table~\ref{tab:classification}.
}
\label{tab:modality-analysis}
\begingroup
\tablefont
\setlength{\tabcolsep}{0pt}
\panelheading{(a) Overall task performance}
\begin{tabular}{@{}L{\dimexpr\linewidth-246pt\relax}*{3}{C{82pt}}@{}}
\toprule
Metric & Fusion & Video nulled & Tracking only \\
\midrule
Classification F1 (\%) & \textbf{83.47} & 81.87 & 82.74 \\
Defensive nDCG@10 & \textbf{.5153} & .5030 & .4938 \\
Offensive nDCG@10 & \textbf{.4478} & .4419 & .4455 \\
Next-second RMSE (yards) & .1685 & .1700 & \textbf{.1612} \\
\bottomrule
\end{tabular}
\par\vspace{2pt}
\panelheading{(b) Per-task classification differences (pp)}
\begin{tabular}{@{}L{\dimexpr\linewidth-286pt\relax}@{\hspace{4pt}}*{3}{C{24pt}}@{\hspace{7pt}}*{3}{C{24pt}}@{\hspace{7pt}}*{4}{C{24pt}}C{28pt}@{}}
\toprule
& \multicolumn{3}{c}{\ch{Tactical attributes}} & \multicolumn{3}{c}{\ch{Passing attributes}} & \multicolumn{5}{c}{\ch{Outcomes and contact}} \\
\cmidrule(lr){2-4}\cmidrule(lr){5-7}\cmidrule(lr){8-12}
Comparison & \ch{Form.} & \ch{\shortstack{Man/\\zone}} & \ch{RPO} & \ch{\shortstack{Pass\\len.}} & \ch{\shortstack{Pass\\loc.}} & \ch{\shortstack{Out\\pocket}} & \ch{\shortstack{Pass\\comp.}} & \ch{Sack} & \ch{\shortstack{QB\\hit}} & \ch{\shortstack{Cont.\\catch}} & \ch{Penalty} \\
\midrule
Fusion $-$ tracking only & \textbf{+0.12} & \textbf{+1.74} & \textbf{+0.50} & $-$1.15 & \textbf{+1.15} & \textbf{+2.27} & $-$2.01 & $-$0.07 & $-$1.08 & \textbf{+4.99} & \textbf{+0.79} \\
Fusion $-$ video nulled & \textbf{+0.12} & \textbf{+0.46} & \textbf{+3.38} & \textbf{+1.81} & \textbf{+1.11} & \textbf{+2.26} & \textbf{+1.91} & \textbf{+0.97} & \textbf{+0.31} & \textbf{+3.15} & \textbf{+1.96} \\
\bottomrule
\end{tabular}
\par\vspace{2pt}
\panelheading{(c) Rollout RMSE differences (yards)}
\begin{tabular}{@{}L{\dimexpr\linewidth-260pt\relax}*{5}{C{52pt}}@{}}
\toprule
Comparison & 1 s & 2 s & 3 s & 4 s & 5 s \\
\midrule
Fusion $-$ tracking only & $+.0074$ & $-.0001$ & $-.0485$ & $-.1169$ & $-.2050$ \\
Fusion $-$ video nulled & $-.0015$ & $-.0035$ & $-.0049$ & $-.0061$ & $-.0062$ \\
\bottomrule
\end{tabular}
\endgroup
\end{table}

\begin{figure}[!t]
\centering
\includegraphics[width=1\linewidth]{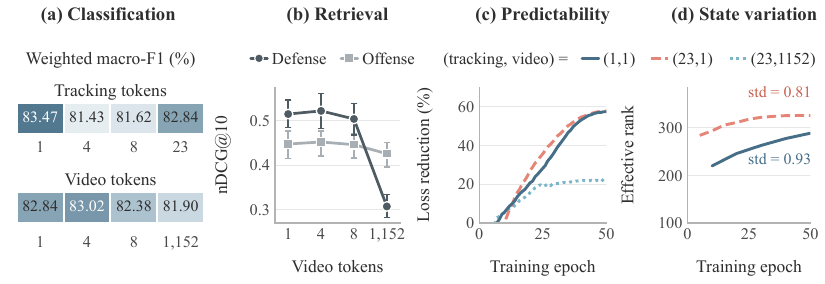}
\caption{\textbf{Compression and predictive learning.} (a) Classification by token budget, varying tracking tokens with one video token and video tokens with 23 tracking tokens. (b) Retrieval nDCG@10 with 95\% intervals. (c) Video-prediction loss reduction relative to copying. (d) Effective rank of the fused states, with the mean per-feature standard deviation at each endpoint. Legends give tracking and video tokens per second (Appendix~\ref{app:compression-mechanism}).}

\label{fig:compression-scaling}
\label{fig:why-compression}
\end{figure}

\begin{figure}[!tb]
\centering
\begin{minipage}[t]{0.49\linewidth}\vspace{0pt}\centering
\includegraphics[width=\linewidth,trim=0 148.8bp 0 0,clip]{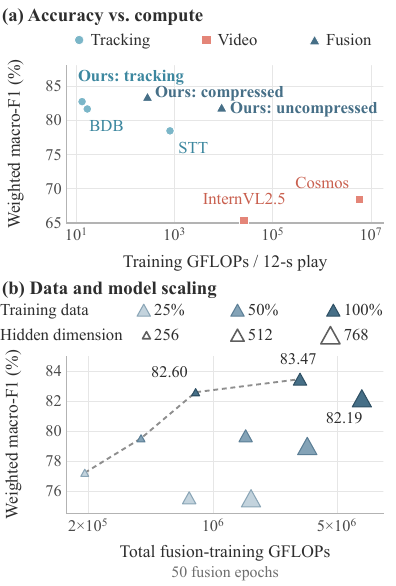}
\end{minipage}\hfill
\begin{minipage}[t]{0.49\linewidth}\vspace{0pt}\centering
\includegraphics[width=\linewidth,trim=0 0 0 132.2bp,clip]{figure6.pdf}
\end{minipage}
\caption{\textbf{Efficiency and scaling.} (a) Training cost versus classification score. The uncompressed point counts only the fusion stage, so its full cost is higher. InternVL2.5 and Cosmos costs are for full-backbone fine-tuning, and their scores use frozen features. (b) Data and model scaling. The dashed line is the nondominated frontier (Appendices~\ref{app:compute} and~\ref{app:scaling}).}

\label{fig:scaling}
\end{figure}

\paragraph{Case studies: why does multimodal fusion help?} Multimodal fusion helps because video reveals physical actions and outcomes that similar tracking patterns can leave ambiguous (Figure~\ref{fig:qualitative-fusion}). In \textbf{(a)}, the nearby paths of the receiver and defender indicate close coverage, but video shows the defender challenging the receiving action. In \textbf{(b)}, converging paths do not establish possession, whereas video supplies evidence of a completed reception. In \textbf{(c)}, the trajectories of the quarterback and running back leave ball handling ambiguous, and video provides visual evidence of their actions as they separate. Fusion correctly identifies this non-RPO play, whereas the video-nulled model predicts RPO.\looseness=-1

\subsection{RQ4: Does compression help, and why?}
\label{sec:analysis-compression}
Compression makes fusion far cheaper and keeps or improves play understanding, as long as each task keeps the structure it needs. We vary the number of tracking tokens with one video token per second, and the number of video tokens with one tracking token for each player and the ball. We then measure classification, retrieval, and next-second forecasting (Figure~\ref{fig:compression-scaling}a,b).
\begin{itemize}
\item \textbf{Quality is kept or improved.} The smallest configuration classifies best, and compact video gives stronger defensive retrieval than dense video features. The exception is next-second forecasting, which suffers under aggressive tracking compression because the coordinate reader needs a separate motion state for each player.
\item \textbf{Fusion becomes far cheaper.} Keeping one token for each player and the ball and compressing video shrinks the fusion input from 1,175 to 24 tokens per second. Compressing each modality to one token per second reduces fusion-training FLOPs by approximately \textbf{\boldmath$3{,}200\times$} relative to uncompressed fusion (Table~\ref{tab:compute-stages}).
\item \textbf{Stage~1 is cheap as well.} Our tracking model alone outperforms BDB in classification with lower training computation. Training the video compressor on cached video features requires approximately \textbf{\boldmath$99\times$} fewer FLOPs than the full-backbone training estimate for InternVL2.5, and \textbf{\boldmath$22{,}000\times$} fewer than that for Cosmos (Appendix~\ref{app:compute}).
\end{itemize}
These results suggest that learned compression concentrates useful information and reduces redundancy.\looseness=-1

\paragraph{Why compression helps.} Compression keeps predictive learning informative by producing more predictable video targets and sustaining the development of compact fused states. For \textbf{video targets}, prediction loss on compressed targets continues to fall relative to copying, and prediction of the 1,152 native video tokens plateaus earlier (Figure~\ref{fig:why-compression}c). This suggests that compression reduces appearance variation, such as turf texture or camera-angle changes, that is less relevant to play dynamics. For \textbf{fused states}, one-token representations retain a wider feature spread, and their effective rank continues rising after the entity-token configuration stabilizes, although the entity-token states start at a higher rank (Figure~\ref{fig:why-compression}d). Together with its classification advantage, these trends support compression as a way to sustain useful predictive learning.

\subsection{RQ5: How do data and model size affect performance?}
\label{sec:analysis-scaling}
More data improves classification at every model width, and the best width depends on the amount of data (Figure~\ref{fig:scaling}b). We compare data and model scaling through classification performance and fusion-training compute. The smallest model performs best with a quarter of the data, the middle width becomes preferable with more data, and the largest width is never preferred in the tested range. Training therefore remains data-limited, so further scaling should grow the training corpus along with model capacity.\looseness=-1

\FloatBarrier

\section{Conclusion}
\label{sec:conclusion}
\label{sec:discussion}

We introduced NFL-World, which learns compact game-state representations from synchronized football tracking and video through causal latent prediction. One set of compact predictive states served classification, tactical retrieval, and motion forecasting, which supports their use as reusable representations of football plays. Compression did not reduce play-understanding quality, and player-level tasks did better when entity correspondence was retained. Adding video through multimodal fusion helped further, with gains in play understanding, tactical similarity, and long-horizon forecasting.

Our scaling experiments suggest that NFL-World is still data-limited, since each increase in training data improved performance. We therefore see broader training data, together with greater fusion capacity, as the next step. With data from seasons beyond 2025, we could also test generalization across seasons and recording conditions, and add expert judgments to complement the annotation-derived tactical relevance we use now. Lastly, we have not yet conditioned motion forecasting on actions, so action-conditioned evaluation is needed to tell whether these predictive states can also support planning and simulation.

\pagebreak
\subsubsection*{Acknowledgments}
We thank Tom Bliss of the NFL, who organized the data and shared it with us.

\bibliography{references}
\bibliographystyle{iclr2027_conference}

\clearpage
\appendix
\linespread{1.034}\selectfont
\etocdepthtag.toc{mtappendix}
\etocsettagdepth{mtchapter}{none}
\etocsettagdepth{mtappendix}{subsection}
\etocsettocstyle{\section*{Appendix Contents}}{}
\tableofcontents
\clearpage
\section{Method details}
\label{app:details}
\label{app:method}
\setcounter{table}{0}
\renewcommand{\thetable}{A\arabic{table}}
\renewcommand{\theHtable}{A\arabic{table}}
\setlength{\belowcaptionskip}{4pt}
\raggedbottom
In this section, we give the implementation details of NFL-World that Section~\ref{sec:method} leaves out, covering the inputs, the encoders and compressors, and the training stages. The notation follows Section~\ref{sec:method}, and the budgets $K_x$ and $K_v$ count tokens per one-second window.

\subsection{Inputs and alignment}
\label{app:method-inputs}
The two streams share a snap-relative clock. Window $t$ covers $[t,t+1)$ seconds relative to the snap and becomes available after its observations have been collected.

\paragraph{Tracking measurements.}
Each window contains ten samples at 10\,Hz for 22 players and the ball. For each entity and frame, the input has eight channels, which are relative field coordinates, two velocity components, $\sin\theta$ and $\cos\theta$ of the body orientation $\theta$, scalar acceleration magnitude, and a validity bit that indicates whether the frame is valid. Body orientation describes where a player faces. Player velocities are obtained from recorded speed and movement direction, while ball velocity is computed by finite differences of its trajectory. We standardize the seven continuous channels using the means and standard deviations of the training set. Invalid frames are zeroed after standardization, and the validity bit is kept so that missing observations remain distinguishable from observed zero-valued features.

\paragraph{Coordinate frame and play interval.}
We rotate coordinates, velocities, and orientation vectors so that the offense always attacks in the same direction. The first valid ball position in the supplied clip gives us the fixed translation anchor, and we keep two additional standardized scalars for the anchor's distance to the attacking end zone and its lateral coordinate.

The play interval starts at the last recognized line-set event before the snap and ends 0.5\,s after the first recognized post-snap end event. End events are tackle, out of bounds, touchdown, incomplete pass, interception, sack, kneel, spike, and fumble, so a completed pass ends at the tackle, out-of-bounds, or touchdown that follows the catch. We limit the interval to eight seconds on either side of the snap and divide it into snap-aligned windows. Windows at either end of the interval can be partially observed, and we mark their missing frames with the validity channel. All baselines use the same plays and intervals.

\paragraph{Video timing and tokenization.}
To place video on the same clock, we use the difference between the tracking and video snap timestamps. Each one-second video window contains four frames resized to $384\times384$. Temporal tubelets of two frames and spatial patches of $16\times16$ pixels yield 1,152 spatiotemporal features per window. The video encoder processes each window independently, with attention restricted to frames in that window.

\subsection{Encoders and compressors}
\label{app:modality-compression}
The encoders extract modality-specific features, and the compressors control how many of those features enter temporal prediction and fusion (Table~\ref{tab:component-sizes}). Compression reduces token count while preserving each modality's feature width.

\paragraph{Tracking encoder.}
A linear map projects each entity's flattened $10\times8$ measurements to the encoder width. We add embeddings for entity type (offense, defense, or ball), playing position, within-play slot, and snap-relative window index, together with a learned projection of the two field-location scalars. A transformer then produces the tracking features $h_t^x\in\mathbb R^{23\times256}$. Its block-causal mask permits interaction among entities in the current and earlier windows. Rotary positions also encode window time, and a final LayerNorm normalizes the encoder output.

A slot associates an entity's observations across windows. It is not a global player identifier and does not require matching that player to a person in video. During tracking pretraining, slot identifiers are randomly permuted within each play and kept consistent across its windows. Fusion feature extraction uses the entity-slot ordering directly without re-randomizing it.

\paragraph{Learned-query compressors.}
For the features $h_t^m\in\mathbb R^{N\times D}$ of modality $m$, the compressor starts from $K$ learned query vectors and updates them by attending to the features. Multihead cross-attention combines content-dependent aggregations of the features, with residual and feed-forward updates refining the queries. The output has $K$ rows regardless of the input token count. Shared query parameters learn through the latent-prediction objective below, and their attention weights and summaries adapt to each window's observed features.

Both compressors initialize their learned query vectors randomly in all main experiments. The tracking compressor maps the current tracking features, which already contain the causal tracking history, to $K_x$ tokens, and the video compressor maps the video features to $K_v$ tokens. Compression separately maps each window's available features to the tokens $z_t^x$ and $z_t^v$ defined in Section~\ref{sec:modality_encoders}.

\paragraph{One-token and entity-token configurations.}
In the one-token configuration, $(K_x,K_v)=(1,1)$, the two output tokens summarize the tracking and video observations for play-level reasoning, and the compressed tracking token summarizes the entity set. In the entity-token configuration, used for tasks requiring separate entity features, we bypass tracking compression and use $z_t^x=h_t^x$, retaining all entity tokens with one video token. The $(23,1)$ configuration provides 24 fusion inputs per second, compared with 1,175 for the entity tokens together with the native video tokens. This shortens the sequence processed by fusion, although the video encoder still processes its native patches.

\begin{table}[!htb]
\centering
\caption{Sizes of the model components. Outputs are per one-second window, and $K_x$ and $K_v$ are the tracking and video token budgets.}
\label{tab:component-sizes}
\tablefont
\begin{tabularx}{\linewidth}{@{}l>{\hsize=1.12\hsize}Y>{\hsize=.88\hsize}Y@{}}
\toprule
Component & Architecture & Output \\
\midrule
Tracking encoder & 6 layers, 8 heads, width 256 & 23 entity tokens of width 256 \\
Tracking compressor & 2 layers, 8 heads & $K_x$ tokens of width 256 \\
Tracking predictor & 6 layers, 8 heads, width 512, with learned projections from and back to width 256 & Next-window tracking tokens \\
Video encoder & V-JEPA~2.1 ViT-B/16, football-adapted & 1,152 tokens of width 768 \\
Video compressor & Learned queries with cross-attention & $K_v$ tokens of width 768 \\
Input adapters & LayerNorm and a linear layer for each modality & Tokens of width 512 \\
Fusion transformer & 6 layers, 8 heads, width 512 & One state per input token \\
Prediction heads & Affine in the one-token configuration, learned-query attention in the entity-token configuration & Width 768 for video and 256 for tracking \\
\bottomrule
\end{tabularx}
\end{table}

\subsection{Football-specific video adaptation}
\label{app:football-adaptation}
We adapt the public V-JEPA~2.1 ViT-B/16 encoder~\citep{murlabadia2026vjepa21} to football by continued pretraining on training-split clips (Table~\ref{tab:football-adaptation}). We summarize each two-frame temporal unit with a Perceiver compressor~\citep{jaegle2021perceiver}, and a temporal predictor estimates the representations of masked units from the visible units. An EMA encoder and compressor supply normalized latent targets for an L1 prediction loss. After adaptation, we retain the video encoder and freeze it for the subsequent video latent-prediction stage.

\begin{table}[!htb]
\centering
\caption{Football-specific adaptation settings of the ViT-B video encoder.}
\label{tab:football-adaptation}
\tablefont
\begin{tabularx}{\linewidth}{@{}lY@{}}
\toprule
Setting & Value \\
\midrule
Input clip & 64 frames at 4\,fps, resized to $384\times384$ \\
Epochs & 20 \\
Updates per epoch & 64 \\
Effective batch size & 256 (8 GPUs $\times$ 8 clips $\times$ 4 accumulation steps) \\
Optimizer & AdamW, $\beta=(0.9,0.999)$, $\epsilon=10^{-8}$ \\
Peak learning rate & $1.73\times10^{-4}$ \\
Learning-rate schedule & Linear decay to $10^{-6}$ over 1,600 updates, 1.25 times the 1,280-update budget \\
Encoder initialization & Frozen for 192 updates, then ramped over the next 64 \\
New-module ramp & First 64 updates \\
Weight decay & 0.04, excluding biases and one-dimensional parameters \\
Target EMA coefficient & 0.99925 \\
Temporal predictor & 12 layers, width 384, 12 heads \\
Initial mask fraction & Uniform between 0.4 and 0.6, in one or two contiguous temporal blocks \\
Final mask block & Placed at the clip end with probability 0.5 \\
Random resized cropping & Area fraction 0.3 to 1.0, aspect ratio 0.75 to 1.35 \\
Precision & BF16 \\
Seed & 0 \\
\bottomrule
\end{tabularx}
\end{table}

\subsection{Modality-specific predictive pretraining}
\label{app:modality-pretraining}
Before fusion, each stream learns to predict its next-window latent features from earlier observations, as introduced in Section~\ref{sec:representation_learning}. An online branch learns by gradient descent, while a target branch supplies a slowly changing reference. For online parameters $\psi$ and target parameters $\bar\psi$, the target update after an optimizer step is
\begin{equation}
    \bar\psi\leftarrow\rho\bar\psi+(1-\rho)\psi,
    \label{eq:app-ema-update}
\end{equation}
where $\rho$ controls target smoothing, and targets receive no gradient. For tracking, the target branch contains the encoder and, when used, the compressor. For video-compressor pretraining, it contains only the compressor because the video encoder is frozen. The temporal predictors belong only to the online branches. Tracking and video-compressor pretraining follow Table~\ref{tab:representation-hyperparameters}.

\paragraph{Tracking prediction.}
The online tracking predictor $Q_x$ reads the causal sequence and predicts the next window's target features. With entity tokens, each prediction is paired with the same entity in the next window, and the L1 loss is averaged over feature channels and valid entity transitions. With one tracking token, it is averaged over channels and valid window transitions. Both online and target tracking encoders use causal masks, so the target for $t+1$ uses observations through that window. The tracking loss applies L1 directly to these features, with no additional normalization.

\paragraph{Video-compressor prediction.}
The football-adapted video encoder $E_v$ stays frozen while its compressor $C_v$ and temporal predictor $Q_v$ learn. Let $h_t^v=E_v(v_t)$, $z_t^v=C_v(h_t^v)$, and $\bar z_t^v=\bar C_v(h_t^v)$, where $\bar C_v$ is the EMA target compressor. The predictor produces $\widetilde z_{t+1}^v=Q_v(z_{\leq t}^v)$. For a batch indexed by $b$, the video term of $\mathcal L_m$ in Eq.~\ref{eq:modality_pretraining} is
\begin{equation}
    \mathcal L_m^{v}=
    \frac{\displaystyle\sum_{b,t} M_{b,t}
       \sum_{k=1}^{K_v}
       \left\|\operatorname{LN}_0(\widetilde z^{\,v}_{b,t+1,k})
       -\operatorname{LN}_0(\operatorname{sg}(\bar z^{\,v}_{b,t+1,k}))\right\|_1}
    {\displaystyle D_vK_v\sum_{b,t}M_{b,t}},
    \label{eq:app-video-compressor}
\end{equation}
where $M_{b,t}$ requires both successive windows to be valid, $D_v=768$, and $\operatorname{sg}$ denotes stop-gradient. The operator $\operatorname{LN}_0$ normalizes each token independently across feature channels without learned affine parameters, so the video objective compares normalized feature patterns. The denominator averages over valid transitions, queries, and feature channels. Gradients update the online compressor and predictor, and the EMA update changes the target compressor.

\begin{table}[!htb]
\centering
\caption{Modality-prediction and fusion-training hyperparameters. The video encoder stays frozen while the video compressor is trained, and both modality branches stay frozen during fusion.}
\label{tab:representation-hyperparameters}
\tablefont
\begin{tabularx}{\linewidth}{@{}lYYY@{}}
\toprule
Setting & Tracking & Video compressor & Fusion \\
\midrule
Epochs & 35 & 20 & 50 \\
Batch size & 256 & 256 & 32 \\
Peak learning rate & $5\times10^{-3}$ & $1.73\times10^{-4}$ & $10^{-3}$ \\
Optimizer & AdamW & AdamW, $\beta=(0.9,0.95)$ & AdamW \\
Warmup & 12\% of steps & 12\% of steps, from one tenth of the peak & 200 steps \\
Decay & Cosine & Cosine, to one hundredth of the peak & Cosine \\
Weight decay & $0.04\rightarrow0.4$ & $0.04\rightarrow0.4$ & 0.05 (matrices) \\
Gradient norm cap & 10 & 10 & 1 \\
Target EMA & $0.998\rightarrow1$ & $0.998\rightarrow1$ & Fixed targets \\
Modality dropout & & & Both streams 0.5, tracking dropped 0.25, video dropped 0.25 \\
\bottomrule
\end{tabularx}
\end{table}

\subsection{Causal fusion and its predictive objective}
\label{app:fusion-training}
Fusion freezes the pretrained encoders and compressors and learns cross-modal dynamics against their fixed features (Table~\ref{tab:representation-hyperparameters}), whereas modality pretraining uses the evolving EMA targets described above. Fusion training updates the adapters, embeddings, transformer, and prediction heads, and these representation-learning objectives use no downstream task labels.

\paragraph{Adapters, embeddings, and attention order.}
A learned adapter, a LayerNorm followed by a linear layer, maps each modality to the width of the fusion transformer. The normalization accommodates the different feature scales of the two streams. Modality embeddings identify tracking versus video, and multi-token configurations additionally use within-modality slot embeddings.

In the interleaved sequence $\ldots,z_{t-1}^x,z_{t-1}^v,z_t^x,z_t^v,\ldots$, rotary positions use the snap-relative window time $t$, while attention order uses the block index, which is $2t$ for the tracking block and $2t+1$ for the video block of window $t$. A valid query can attend to valid keys from its own or an earlier block, which permits all tracking entities in a window to interact before incorporating that window's video. As a result, $s_t^x$ contains tracking through $t$ and video through $t-1$, while $s_t^v$ also contains video from $t$. This ordering supplies separate states for current-video and next-tracking prediction.

\paragraph{Prediction heads.}
In the one-token configuration, affine heads map $s_t^x$ to the current-video prediction $\widehat z_t^v$ and $s_t^v$ to the next-tracking prediction $\widehat z_{t+1}^x$. The entity-token head departs from this form of Section~\ref{sec:representation_learning}, in that next-tracking queries additionally read the current tracking-position states $s_t^x$. This preserves the same causal boundary while adding entity-specific conditioning. The entity-token configuration uses a single learned video query to pool the tracking block and 23 learned tracking queries to read both current blocks,
\begin{align}
    \widehat z_t^v
      &=W_v\!\left(\operatorname{LN}_v
         \bigl(\operatorname{MHA}(r_v,s_t^x,s_t^x)\bigr)\right),\\
    \widehat z_{t+1}^x
      &=W_x\!\left(\operatorname{LN}_x
         \bigl(\operatorname{MHA}(U_x+S_x,s_t,s_t)\bigr)\right),
    \qquad s_t=[s_t^x;s_t^v].
    \label{eq:app-dense-heads}
\end{align}
Here MHA is multihead attention with query, key, and value arguments. The query $r_v$ produces one video prediction, while the rows of $U_x$ and the tracking-slot embeddings $S_x$ identify the 23 entity predictions. Learned normalizations and output maps return the token widths of video and tracking. These prediction queries aggregate the fused states and are distinct from the compression queries, which aggregate encoder features before fusion.

\paragraph{Normalized loss.}
Both prediction terms in Eq.~\ref{eq:fusion_loss} use the channel-averaged distance between a prediction $\widehat z$ and its target $z$ of width $D$, which is \mbox{$D^{-1}\|\operatorname{LN}_0(\widehat z)-\operatorname{LN}_0(z)\|_2^2$}. We average over target slots and valid windows, then add the two modality losses with equal weight.

\paragraph{Modality dropout.}
One draw per play selects (1) both streams, (2) tracking dropout, or (3) video dropout, with the probabilities of Table~\ref{tab:representation-hyperparameters}, and the chosen condition applies across the play. Every token in a dropped stream is replaced by its learned null token plus its modality embedding, removing both content and slot embeddings. Both original target streams and both losses remain active, so the network still learns to predict the missing stream's targets from the available observations.

\FloatBarrier
\section{Evaluation protocol}
\label{app:evaluation}
\setcounter{table}{0}
\renewcommand{\thetable}{B\arabic{table}}
\renewcommand{\theHtable}{B\arabic{table}}
In this section, we describe how the learned representations are read for the three tasks of Section~\ref{sec:experiment-setup} and how we score them (Table~\ref{tab:protocols}).
A reader maps representation features to task outputs, which are (1) play labels, (2) a similarity score between two plays, or (3) future player coordinates, and each task has its own fitted reader. Classification uses the one-token configuration and adapts the compressors and the fusion transformer with task labels. Retrieval and forecasting use the entity-token configuration and keep the representation fixed while fitting their readers. All tasks use the game-disjoint split described in the main text.

\label{app:training-protocol}
During representation training, we evaluate classification every five epochs with a reader fitted on 3,000 labeled training plays for 20 epochs. These evaluations operate on copies of the representation modules and do not modify representation training. We retain the checkpoint with the highest validation weighted macro-F1 and the final checkpoint as candidates for full evaluation, and the same classification validation criterion applies to the baselines.

\begin{table}[!htb]
\centering
\caption{Task inputs, reader outputs, and parameter updates for NFL-World. The modality encoders remain frozen in all three evaluations.}
\label{tab:protocols}
\tablefont
\begin{tabularx}{\linewidth}{@{}l*{3}{Y}@{}}
\toprule
Task & Reader input & Reader output & Parameters fitted with task supervision \\
\midrule
Classification & Valid fused states across the observed play & Class logits for each classification task & Compressors, input adapters, fusion transformer, and attentive reader \\
Retrieval & Frozen player-by-time features for a query and candidate play & Player-matching similarity score & Temporal pooling, player-slot embeddings, and residual MLP \\
Forecasting & Frozen entity features, last observed position, and velocity & Ten coordinate residuals for the next second & Coordinate reader, including entity-slot embeddings when used \\
\bottomrule
\end{tabularx}
\end{table}

\subsection{Tasks and labels}
\label{app:labels}
The classification labels describe tactical attributes, passing attributes, and play outcomes (Table~\ref{tab:task-definitions}).
Play-by-play records supply outcome annotations, while play charting supplies formation, coverage, RPO, and interaction annotations. Labels are joined to tracking and video by play identity. An unavailable annotation is treated as missing rather than as a negative example and is excluded from the corresponding task loss and metric.

Table~\ref{tab:evaluation-pools} gives the evaluation pools. For retrieval, all methods rank the same queries against the same database within each side, and the database plays come from training games. Eligible plays are dropbacks, play-action passes, screens, and RPOs with the required charting, and two plays lack the offensive-token eligibility required for the offensive pool.

\begin{table}[!htb]
\centering
\caption{The eleven classification tasks and their weights in the overall score. Pass location has three classes, and the other ten tasks have two.}
\label{tab:task-definitions}
\tablefont
\begin{tabularx}{\linewidth}{@{}llYc@{}}
\toprule
Group & Task & Label meaning & Weight \\
\midrule
Tactical attributes & Formation & Charted offensive formation, shotgun or under center & 1 \\
 & Man/zone & Charted defensive coverage, man or zone & 1 \\
 & RPO & Whether the play is charted as a run-pass option & 1 \\
\addlinespace
Passing attributes & Pass length & Short or deep in the play-by-play record, where deep is more than 15 air yards & 0.5 \\
 & Pass location & Left, middle, or right in the play-by-play record & 0.5 \\
 & QB out of pocket & Whether the quarterback leaves the pocket & 1 \\
\addlinespace
Outcomes and contact & Pass completion & Whether the pass is completed & 1 \\
 & Sack & Whether the quarterback is sacked & 1 \\
 & QB hit & Whether a quarterback hit is recorded & 1 \\
 & Contested catch & Whether the receiving action is charted as contested & 1 \\
 & Penalty & Whether a penalty is recorded for the play & 1 \\
\bottomrule
\end{tabularx}
\end{table}

\begin{table}[!htb]
\centering
\caption{Evaluation pools and bootstrap resamples. Query and database games are disjoint. Since 495 of the 580 defensive test queries have a grade-3 database match, the highest possible mean Precision@1 is 85.34\%.}
\label{tab:evaluation-pools}
\tablefont
\begin{tabular}{@{}lrr@{}}
\toprule
Pool & Validation & Test \\
\midrule
Plays for classification and forecasting & 916 & 966 \\
Retrieval queries per side & 558 & 580 \\
Games in each query pool & 14 & 14 \\
\midrule
Retrieval database, defensive plays & \multicolumn{2}{c}{10,100} \\
Retrieval database, offensive plays & \multicolumn{2}{c}{10,098} \\
\midrule
Bootstrap resamples, single model & \multicolumn{2}{c}{2,000} \\
Bootstrap resamples, paired retrieval difference & \multicolumn{2}{c}{10,000} \\
Bootstrap resamples, paired rollout difference & \multicolumn{2}{c}{5,000} \\
\bottomrule
\end{tabular}
\end{table}

\subsection{Play classification}
\label{app:classification-reader}
For play classification, an attentive reader pools the fused states of the whole observed play with one learned query per task (Table~\ref{tab:reader-settings}).
Each task's query attends to all valid fused states of the play as keys and values through a shared attention layer, with invalid positions masked. The resulting task-specific pooled vector passes through LayerNorm, a shared width-preserving linear layer, GELU, and a second LayerNorm, and a separate linear output layer for each task produces its class logits. Different tasks can attend to different parts of the same play. The reader summarizes the available play sequence and reads the outputs of the fusion transformer.

\paragraph{Parameters updated for classification.}
Reader fitting updates copies of the compressors, input adapters, and fusion transformer, while the tracking and video encoders and the modality, slot, and null embeddings remain frozen. The attentive reader, including its task queries, shared attention and MLP, and task-specific output layers, is trained jointly with these adapted modules. Validation weighted macro-F1 selects the fitted classifier epoch. Unless stated otherwise, NFL-World classification results use pretraining seed~0 and this lightly tuned setting.

\paragraph{Training objective and metrics.}
The reader is trained jointly across the labeled classification tasks with class-weighted cross-entropy. Each task's loss is normalized by the sum of its valid examples' class weights, the resulting task losses are averaged, and missing labels contribute no loss. For each task, macro-F1 averages the classwise F1 scores with equal weight across that task's evaluated classes. The reported overall score is a separate weighted average across the eleven tasks, with the weights of Table~\ref{tab:task-definitions}, and these reporting weights do not enter the training loss. For each model, one fitted classifier supplies all eleven reported task scores.

\begin{table}[!htb]
\centering
\caption{Reader fitting settings. (a) Settings for each task. (b) Learning rates of the modules tuned for classification, where both modality encoders and the modality, slot, and null embeddings stay frozen.}
\label{tab:reader-settings}
\label{tab:classification-rates}
\begingroup
\tablefont
\panelheading{(a) Fitting settings by task}
\begin{tabularx}{\linewidth}{@{}lYYY@{}}
\toprule
Setting & Classification & Retrieval & Forecasting \\
\midrule
Reader & Attentive reader, 4 heads, one query per task & Late interaction with Sinkhorn matching, $\epsilon=0.05$, 20 iterations & Coordinate reader, hidden width 512, with an entity-slot embedding of width 32 for shared tokens \\
Loss & Class-weighted cross-entropy & InfoNCE-style, 8 negatives, $\tau=0.05$ & Squared position error \\
Epochs & 30 & Up to 40 & 20 \\
Optimizer & AdamW, gradient norm cap 5, BF16 precision & AdamW & AdamW \\
Learning rate & Panel b & $10^{-3}$ & $10^{-3}$ or $3\times10^{-3}$ \\
Schedule & Constant & Cosine & Cosine \\
Weight decay & $10^{-4}$ & $10^{-4}$ & $10^{-4}$ \\
Batch size & 64 & 256 & 4,096 \\
Selected by & Validation weighted macro-F1 & Validation nDCG@10 & Validation coordinate RMSE \\
\bottomrule
\end{tabularx}
\par\vspace{2pt}
\panelheading{(b) Classification learning rates by module}
\begin{tabularx}{\linewidth}{@{}*{5}{>{\centering\arraybackslash}X}@{}}
\toprule
Attentive reader & Tracking compressor & Video compressor & Input adapters & Fusion transformer \\
\midrule
$10^{-3}$ & $3\times10^{-3}$ & $10^{-4}$ & $10^{-4}$ & $10^{-5}$ \\
\bottomrule
\end{tabularx}
\endgroup
\end{table}

\subsection{Similarity rubric for retrieval}
\label{app:retrieval}
Given a query play, retrieval ranks plays from a database by tactical similarity, and a deterministic similarity rubric defines which plays count as similar (Table~\ref{tab:rubric-constants}).
Offense and defense are evaluated separately. The rubric uses charted annotations and tracking-derived descriptors to assign relevance to each pair of query and candidate plays, independently of the learned retrieval reader, and it supplies supervision for the reader and the reference ranking for evaluation. It scores a pair of plays in four steps.
\begin{enumerate}[leftmargin=*,topsep=2pt plus 2pt,itemsep=2pt plus 2pt,parsep=0pt,partopsep=0pt]
\item \textbf{Tokens.} Each play is described by a list of player tokens, defined below for defense and for offense.
\item \textbf{Matching.} Token-pair similarities are aggregated with a maximum-weight one-to-one matching (Eq.~\ref{eq:app-rubric-assignment}), which is independent of the order in which players appear in each token list.
\item \textbf{Reflection.} The rubric compares the original candidate and its lateral reflection and retains the larger score. Reflection exchanges left and right assignments on defense, and player sides and quarterback rollout direction on offense.
\item \textbf{Relevance grades.} The score is converted into one of four relevance grades with the thresholds of Table~\ref{tab:grade-thresholds}, and grades 0 through 3 indicate increasing similarity under the corresponding rubric.
\end{enumerate}

\paragraph{Weighted player matching.}
Both rubrics compute the maximum-weight matching by Hungarian assignment. For query tokens $i$ and candidate tokens $j$, let $w_i,w_j$ be their weights, $\sigma_{ij}$ their compatibility, and $\mathcal M$ a matching with no repeated token. We define
\begin{equation}
 A(q,c)=\frac{2}{W_q+W_c}
       \max_{\mathcal M}\sum_{(i,j)\in\mathcal M}
       \frac{w_i+w_j}{2}\,\sigma_{ij},
 \qquad W_q=\sum_i w_i,\quad W_c=\sum_j w_j.
 \label{eq:app-rubric-assignment}
\end{equation}
For two eleven-player defenses, this matches all eleven tokens. For offensive token sets of different sizes, unmatched tokens add nothing to the numerator, but their weights remain in the denominator. A token category $a$ with frequency $p_a$ among training tokens has weight
\begin{equation}
 w_a=\frac{\log(1/p_a)}{H},
 \qquad H=-\sum_b p_b\log p_b,
 \label{eq:app-rubric-idf}
\end{equation}
so less frequent categories receive greater weight.

\paragraph{Defense.}
Each defender is represented by a role type (rush, man, deep zone, or underneath zone), a charted coverage assignment when present, and a position group, which is interior defensive line, edge, linebacker, or defensive back. Defenders without a charted coverage assignment are represented as rushers, and plays without any charted defender assignments are excluded. Weights are estimated separately for each zone assignment, one shared man-coverage category, and each pass-rusher position group.

Table~\ref{tab:rubric-constants}a gives the content score between two tokens of the same role type, with the following groups.
\begin{itemize}
\item \textbf{Deep zone.} The left and right regions each combine that side's half-field, third-field, and inside and outside quarter-field assignments, and the middle region combines the central third, deep-free, and prevent assignments.
\item \textbf{Underneath zone.} The three families are flat coverage, curl/flat coverage, and hook/curl coverage together with the hole assignment, with left and right variants in the same family.
\item \textbf{Rush.} The position groups are ordered as interior line, edge, linebacker, and defensive back.
\end{itemize}
Writing $\mu(c)$ for the reflected candidate, defensive relevance is
\begin{equation}
 S_{\mathrm{def}}(q,c)=\max\{A(q,c),A(q,\mu(c))\}.
\end{equation}

\paragraph{Offense.}
Offensive tokens describe wide receivers, tight ends, running backs, and fullbacks using snap alignment, side, position group, and route information. A player marked as running a route becomes a route token when its charted label belongs to the twelve-label route vocabulary, and the remaining skill-player rows become blocker tokens. When fewer than five skill-player rows are present, synthetic offensive-line blockers fill the shortfall, and token sets are capped at seven. Route depth is the maximum downfield displacement from the line of scrimmage between the snap and the first recognized throw. Route-token weights use Eq.~\ref{eq:app-rubric-idf} with route-label frequencies among training route tokens, and blocker tokens have weight 0.40.

For two route tokens, compatibility is
\begin{equation}
 \sigma_{ij}^{\mathrm{route}}
  =\bigl(0.55R_{ij}+0.25D_{ij}+0.20B_{ij}\bigr)
    \gamma_{ij}\delta_{ij},
 \label{eq:app-offensive-token}
\end{equation}
with the terms of Table~\ref{tab:rubric-constants}b. The route families are vertical routes (go, post, corner, and wheel), in-breaking routes (slant, in, cross, and angle), out-breaking routes (out and flat), settle routes (hitch), and screens. A route token and a blocker token have zero compatibility, and two blockers have compatibility $\gamma_{ij}(0.5+0.5B_{ij})$. These compatibilities define the route and blocker matching score $A_{\mathrm{off}}$ through Eq.~\ref{eq:app-rubric-assignment}.

The context score $C(q,c)$ is the mean of the available personnel, formation-shape, quarterback-alignment, motion, and quarterback-drop comparisons, where formation shape is the unordered pair of non-backfield token counts on the two sides. The offensive score combines this context score with route and blocker matching,
\begin{equation}
 S_{\mathrm{off}}(q,c)
  =\max_{c'\in\{c,\mu(c)\}}F(q,c')L(q,c')
     \bigl[0.85A_{\mathrm{off}}(q,c')+0.15C(q,c')\bigr],
 \label{eq:app-offensive-rubric}
\end{equation}
where $F$ is the play-family factor and $L$ the launch factor of Table~\ref{tab:rubric-constants}c. A quarterback release with an absolute lateral displacement below 4 yards is classed as pocket, and larger displacements define the two rollout directions.

\begin{table}[!htb]
\centering
\caption{Constants of the similarity rubric. (a) Content score between two defensive tokens of the same role type. Tokens of different role types score 0, and the score is multiplied by 0.70 for different position groups, except for rushers. (b) Terms of the route-token compatibility. (c) Offensive context components and play-level factors.}
\label{tab:rubric-constants}
\begingroup
\tablefont
\panelheading{(a) Defensive content score}
\begin{tabularx}{\linewidth}{@{}lYYY@{}}
\toprule
Role type & Score 1 & Score 0.60 & Score 0.30 \\
\midrule
Man & Any two man-coverage assignments & & \\
Deep zone & Identical assignment & Same lateral region & Other regions \\
Underneath zone & Identical assignment & Same family & Other families \\
Rush & Same position group & Adjacent groups & More distant groups \\
\bottomrule
\end{tabularx}
\par\vspace{2pt}
\panelheading{(b) Route-token compatibility}
\begin{tabularx}{\linewidth}{@{}llY@{}}
\toprule
Term & Weight & Value \\
\midrule
Route label $R$ & 0.55 & 1 for equal labels, 0.60 for the same family, 0 otherwise \\
Depth band $D$ & 0.25 & 1, 0.60, 0.20, and 0 for bands 0, 1, 2, and 3 apart, with bands below 0, $[0,5)$, $[5,14)$, and at least 14 yards \\
Alignment $B$ & 0.20 & Table~\ref{tab:rubric-alignment} \\
Position group $\gamma$ & Factor & 1 for equal groups, 0.70 otherwise \\
Side $\delta$ & Factor & 1 for the same side, 0.85 for opposite sides \\
\bottomrule
\end{tabularx}
\par\vspace{2pt}
\panelheading{(c) Context components and play-level factors}
\begin{tabularx}{\linewidth}{@{}lY@{}}
\toprule
Component & Value \\
\midrule
Personnel & 1 for the same category, 0.50 between two of the 11, 12, and 21 personnel categories, 0 otherwise \\
Formation shape & 1 for equal shapes, 0.40 otherwise \\
Quarterback alignment & 1, 0.50, and 0 for equal, adjacent, and two-apart bands, with band limits at $-2$ and $-4$ yards \\
Quarterback drop & 1, 0.50, and 0 for equal, adjacent, and two-apart bands, with band limits at $-5$ and $-8$ yards \\
Motion & 1 for agreement, 0 for disagreement \\
Play family $F$ & 1 for equal families, 0.60 for dropback against play action, 0.50 for either against RPO, 0.20 for screen against another family \\
Launch $L$ & 1 for equal classes, 0.90 for opposite rollout directions, 0.75 for pocket against rollout \\
\bottomrule
\end{tabularx}
\endgroup
\end{table}

\begin{table}[!htb]
\centering
\caption{Relevance-grade thresholds of the two similarity rubrics.}
\label{tab:grade-thresholds}
\tablefont
\begin{tabularx}{\linewidth}{@{}lcccY@{}}
\toprule
Rubric & $\theta_1$ & $\theta_2$ & $\theta_3$ & How the thresholds are set \\
\midrule
Defense & 0.6683 & 0.8570 & 1.0 & Fixed rubric cutoffs, so grade 3 requires an exact match up to tolerance \\
Offense & 0.495 & 0.632 & 0.744 & 75th, 95th, and 99.5th percentiles of training-pair scores \\
\bottomrule
\end{tabularx}
\end{table}

\begin{table}[!htb]
\centering
\caption{Offensive alignment compatibility $B_{ij}$. The matrix is symmetric. Alignment is backfield for a snap depth below $-2.75$ yards. Otherwise, it is tight when the lateral distance beyond the outermost lineman is below 4 yards, outside when the player is widest on its side, and slot in all other cases.}
\label{tab:rubric-alignment}
\tablefont
\begin{tabular}{@{}lrrrr@{}}
\toprule
 & Backfield & Tight & Outside & Slot \\
\midrule
Backfield & 1.00 & 0.30 & 0.10 & 0.30 \\
Tight & 0.30 & 1.00 & 0.25 & 0.50 \\
Outside & 0.10 & 0.25 & 1.00 & 0.50 \\
Slot & 0.30 & 0.50 & 0.50 & 1.00 \\
\bottomrule
\end{tabular}
\end{table}

\subsection{Similar-play retrieval reader}
\label{app:retrieval-reader}
The late-interaction reader keeps one feature per valid player until the two plays are compared (Table~\ref{tab:reader-settings}). We use the frozen fused states at the tracking positions of the side's eleven players over the first eight post-snap windows, excluding the ball. Their width is $d=512$. Let $f_{t,p}\in\mathbb R^d$ be the frozen feature of player $p$ at time $t$, $m_{t,p}\in\{0,1\}$ its validity mask, and $\alpha_t=\operatorname{softmax}(\eta)_t$ the weights given by learned temporal logits $\eta_t$. For each player, the reader computes
\begin{equation}
    \bar f_p=\frac{\sum_t\alpha_t m_{t,p}f_{t,p}}
                       {\max(\sum_t\alpha_t m_{t,p},10^{-6})},
    \quad \tilde f_p=\bar f_p+b_p,\quad
    e_p=\operatorname{normalize}\bigl(\tilde f_p+\operatorname{MLP}(\tilde f_p)\bigr).
    \label{eq:app-retrieval-tower}
\end{equation}
The learned player-slot embedding $b_p$ is initialized to zero, the residual MLP has widths $d,2d,d$ with GELU, and the final normalization gives a unit-length player vector $e_p$. Offensive and defensive readers are fitted separately, and within each reader the same parameters encode query and candidate plays.

\paragraph{Matching players across plays.}
For a query with $n_q$ valid players and a candidate with $n_c$ valid players, the matrix $S_{ij}=e_i(q)^\top e_j(c)$ contains all player-pair cosine similarities. Balanced entropic transport finds a soft matching between the two player sets,
\begin{equation}
    \Pi^\star=\arg\max_{\Pi\mathbf1=\mathbf1/n_q,\,\Pi^\top\mathbf1=\mathbf1/n_c,\,\Pi\geq0}
           \{\langle\Pi,S\rangle+\epsilon H(\Pi)\},
    \qquad s(q,c)=\langle\Pi^\star,S\rangle,
    \label{eq:app-retrieval-score}
\end{equation}
where the marginals give every valid player equal mass and $H$ is entropy. We obtain $\Pi^\star$ with log-domain Sinkhorn iterations, and the final ranking score $s(q,c)$ averages player-pair similarities under this matching and excludes the entropy term.

\paragraph{Reader supervision.}
For each training query, a cross-game, grade-3 candidate supplies the positive, and the negatives are sampled below the first relevance threshold, two from each of four rubric-score bins. Negatives may come from any training game, and there are no additional in-batch negatives. The reader is trained with an InfoNCE-style objective~\citep{oord2018cpc}, and only the reader parameters are optimized. Each representation receives its own reader, and validation nDCG@10 selects it separately for offense and defense.

\paragraph{Ranking metrics.}
We report nDCG and Precision at ranks 1 and 10. nDCG rewards all nonzero relevance grades and their rank order, with gain $2^{g}-1$ for grade $g$, whereas Precision measures the fraction of grade-3 matches among the top $k$ results. Both metrics average over queries, separately for offense and defense.

\subsection{Player-motion forecasting}
\label{app:forecasting}
The forecasting reader maps an observed play prefix to player coordinates over the next second (Table~\ref{tab:reader-settings}). It predicts all ten samples in this interval directly from the observed features and kinematics. In the entity-token configuration, a player's feature concatenates its fused state at the tracking position and its prediction-query feature before the final tracking projection (Eq.~\ref{eq:app-dense-heads}), with each component independently normalized across channels. The prediction query attends to both modalities in the current observed window, so the combined feature includes current-window video and earlier context, and it uses no observations after the forecast cutoff.

\paragraph{Coordinate output.}
Let $t_\star$ denote the observation cutoff in seconds relative to the snap. For entity $p$, write $f_{t_\star,p}$ for the feature available at this cutoff, $r_{t_\star,p}\in\mathbb R^2$ for its last observed position in yards, and $u_{t_\star,p}\in\mathbb R^2$ for its last observed velocity in yards per second. The reader $R$ outputs ten two-dimensional residuals for the next second,
\begin{equation}
\begin{aligned}
    \widehat r_{t_\star+\Delta_j,p}
       &=r_{t_\star,p}+\Delta_ju_{t_\star,p}
        +R\!\left([f_{t_\star,p};r_{t_\star,p}/10;u_{t_\star,p}/10]\right)_j,\\
    \Delta_j&=\frac{j}{10},\qquad j=1,\ldots,10.
\end{aligned}
    \label{eq:app-coordinate-reader}
\end{equation}
The term $r_{t_\star,p}+\Delta_ju_{t_\star,p}$ extrapolates at constant velocity, and the learned residual adjusts this trajectory. For entity tokens, the reader normalizes the concatenated feature, position, and velocity vector and applies a hidden linear layer, GELU, and an output linear layer. For shared compressed tokens in the token-budget comparison, it normalizes the feature vector and concatenates a learned entity-slot embedding, which identifies the entity to decode, and the kinematic inputs.

\paragraph{Fitting and coordinate RMSE.}
We fit the reader by minimizing squared position error over valid targets. Training examples can include the ball, but all reported forecasting metrics exclude it. Tracking and fusion use separately fitted readers with the same architecture family, fitting data, budget, and selection rule. Let $\mathcal V$ be the set of valid evaluated player frames in the next second, with predicted and true coordinates $(\hat x_i,\hat y_i)$ and $(x_i,y_i)$. We report
\begin{equation}
\operatorname{RMSE} = \sqrt{\frac{\sum_{i\in\mathcal V}\big[(\hat x_i-x_i)^2+(\hat y_i-y_i)^2\big]}{2|\mathcal V|}},
\label{eq:forecast-metric}
\end{equation}
which averages over both spatial coordinates as well as valid player frames and is in yards. The next second covers ten offsets after the cutoff, so the reported RMSE measures error throughout this interval.

\paragraph{Autoregressive rollout.}
For longer horizons, we roll the model out autoregressively, with the observed multimodal prefix as context. At each rollout step, (1) predicted tracking tokens are fed back into the fusion model, while predicted video tokens are not, (2) video slots after the observation cutoff contain the learned null token, and (3) the same next-second coordinate reader decodes the prediction. From the second step onward, the reader's position and velocity inputs come from the preceding prediction in place of the last observed values. We report coordinate RMSE over each later second, and the tracking-only model is rolled out in the same way.

\subsection{Confidence intervals}
\label{app:intervals}
Confidence intervals for retrieval and rollout come from a bootstrap that resamples test games (Table~\ref{tab:evaluation-pools}). For a single model, each resample draws query games with replacement and keeps all queries of the games it draws, and the model, database, and ranked results all stay the same. The 2.5th and 97.5th percentiles of the resampled mean give the 95\% interval. For the difference between fusion and its tracking-only model or its video-nulled control, in retrieval and in rollout, we use a paired version. Each resample draws the test games with replacement, scores both models on the same games, and pools the five reader seeds, and the percentiles of the resampled difference give the interval.

\FloatBarrier
\section{Baselines}
\label{app:baselines}
\setcounter{table}{0}
\renewcommand{\thetable}{C\arabic{table}}
\renewcommand{\theHtable}{C\arabic{table}}
In this section, we give the architectures, adaptations, and fitting settings of the baselines. Each baseline is evaluated on the same plays, intervals, and splits as NFL-World.

\subsection{Tracking baselines}
\label{app:tracking-baselines}
The tracking baselines are BDB, STT, and Sports-Traj (Table~\ref{tab:tracking-baselines}).
\begin{itemize}
\item \textbf{BDB.} The BDB baseline first learns a tracking representation through supervised trajectory prediction. Its temporal convolutional encoder processes each player separately, and a player transformer combines the resulting features. Inputs include position, orientation, and velocity, together with team side and the last observed position, and partially observed input windows are padded. The competition-specific landing-point and receiver-role inputs are not available here, and training uses the main Gaussian negative log-likelihood, without the auxiliary speed and acceleration loss, and a single model. Dynamic features and displacement targets are standardized using training-set statistics. For classification, this representation is frozen, and the reader attends to its post-transformer features across valid times and players, after per-channel standardization using training-set statistics. A single fitted reader state supplies all reported task scores.
\item \textbf{STT.} STT is trained end to end as a supervised classifier, following its original training recipe, which makes it the exception to frozen-backbone baseline classification. The six input features are position relative to a fixed football anchor, two velocity components, team side, and distance to the anchor. After input batch normalization and feature embedding, the transformer processes the 22 players within each frame. Mean pooling over players and valid frames yields a play vector, and the original decoder maps this vector to separate task-specific linear heads. Training averages unweighted cross-entropy across the trained tasks, ignoring missing labels. For forecasting, STT uses a separate model, in which a SportsTransformer encodes the players within each observed frame, temporal averaging yields a feature for each player, and a head predicts all future displacement frames directly. This forecaster is trained end to end on displacement targets standardized using training-set statistics, and its input augmentation and standardization follow the BDB window pipeline.
\item \textbf{Sports-Traj.} We also train Sports-Traj~\citep{xu2025sportstraj} on our training plays with its released code and recipe, select its history length on validation, and score it on the same test windows with the same coordinate RMSE. Its released checkpoint reproduces the published Football-U result (Table~\ref{tab:football-u}), and its four-second result comes from a separate model trained with a four-second future.
\end{itemize}
For the next-second comparison, we evaluate the first ten predicted frames from each fitted BDB and STT forecaster, and the two-, three-, and four-second rows use the following blocks of ten frames of the same predictions. These are direct predictions from the unchanged trained output heads.

\begin{table}[!htb]
\centering
\caption{Training settings of the BDB and STT baselines.}
\label{tab:tracking-baselines}
\tablefont
\begin{tabularx}{\linewidth}{@{}l>{\hsize=1.22\hsize}Y>{\hsize=.86\hsize}Y>{\hsize=.90\hsize}Y>{\hsize=1.02\hsize}Y@{}}
\toprule
Setting & BDB & BDB reader & STT classifier & STT forecaster \\
\midrule
Architecture & Temporal convolution per player, then a 3-layer, 8-head transformer of width 256 and feed-forward width 1,024 & Attentive reader, 4 heads, one query per task & 8 layers, width 512, 16 heads, feed-forward width 2,048, dropout 0.3, decoder width 128 & SportsTransformer per frame, head of hidden width 512 \\
Input & Up to 20 frames at 10\,Hz, augmented by temporal shift with probability 0.675, rotation and reflection with probability 0.5 each, and Gaussian position shifts of 1 and 1.5 yards & Frozen features of width 256 & 48 frames sampled across the play & 20 frames, augmented as BDB \\
Output & 48 future displacement frames & Class logits & Class logits & 48 future displacement frames \\
Loss & Gaussian negative log-likelihood & Class-weighted cross-entropy & Unweighted cross-entropy & Masked mean-squared error \\
Optimizer & RAdam & AdamW & AdamW & AdamW \\
Learning rate & $5\times10^{-4}$, constant & $10^{-3}$, constant & $10^{-4}$, constant & $10^{-4}$, cosine \\
Epochs & 35 & 30 & Up to 200, patience 10 & 35, patience 10 \\
Other settings & Weight decay $10^{-4}$, batch size 64, gradient norm cap 200, FP16 & Weight decay $10^{-4}$, batch size 256, gradient norm cap 5 & Batch size 256, as 64 $\times$ 4 accumulation steps & Weight decay $10^{-4}$, gradient norm cap 1, FP16 \\
Selected by & EMA with decay 0.9995, RMSE over 48 frames & Task-weighted validation score & Validation macro-F1 & Validation RMSE over 48 frames \\
\bottomrule
\end{tabularx}
\end{table}

\subsection{Video baselines}
\label{app:video-baselines}
Every video baseline keeps its backbone frozen and receives video through its native preprocessing pipeline (Table~\ref{tab:video-inputs}).
We compare Cosmos-Predict2.5-2B~\citep{nvidia2025cosmospredict25}, the Wan2.2-5B video backbone of Motus~\citep{bi2025motus}, Qwen3-VL-2B, InternVL2.5 (InternViT), and the public and football-adapted V-JEPA~2.1 ViT-B checkpoints. Every model receives the same clips and observed play intervals, and frames beyond the last used second repeat the boundary frame. Both diffusion models receive a fixed, task-neutral scene description shared across plays, retained after a validation comparison with an empty prompt, and the action tokens of Motus remain noise.

\paragraph{Classification readers.}
For Cosmos, Motus, and Qwen3-VL, we extract hidden states at video-token positions and pool them into $6\times6$ spatial cells at two temporal slices per second. Features are standardized per dimension using training-set statistics, a learned linear projection maps each backbone's feature width to a common width, and the same attentive reader uses learned task queries and separate classification heads (Table~\ref{tab:video-readers}). For Cosmos and Motus, validation also selects between neutral and empty text conditioning. The reported InternVL2.5 and public V-JEPA~2.1 rows use native-feature readers. InternVL2.5 uses the frozen InternViT-300M-448px-V2\_5 vision encoder without a language model, and each reader uses self-attention blocks followed by learned-query cross-attention and an MLP, with separate task heads.

\paragraph{Forecasting heads.}
For each play and cutoff second $t$, we use tokens from seconds $t-1$ and $t$, standardized using training-set statistics, and all features exclude frames after the forecast cutoff. Each model uses the same coordinate-head design, which is a linear projection with learned position embeddings, followed by either mean pooling or per-player cross-attention. Attention queries encode player identity, last observed position, and velocity. A two-layer MLP combines the readout with these player attributes and predicts offsets from constant-velocity motion for the ten frames of the target second.

We fit a separate head for each of the first four future seconds, with backbone weights frozen. We retain the best validation epoch and jointly select the feature layer, readout, and learning rate by mean validation coordinate RMSE across the three horizons, before evaluating test once, and the fourth-second head reuses the selected configuration. All these baselines use the same evaluation windows and coordinate-RMSE definition as Table~\ref{tab:forecast}c.

\paragraph{Feature extraction.}
The backbones differ in how features are extracted for a forecast cutoff.
\begin{itemize}
\item \textbf{Cosmos.} We use the publicly released, post-trained Cosmos-Predict2.5-2B. The video autoencoder produces 24 latent frames per segment, and we add Gaussian noise and run one diffusion-transformer forward pass in text-to-world mode. The noise level stays fixed while feature depth is selected on validation. Because Cosmos attends across its entire segment, we construct a separate segment for each forecast cutoff, ending at the last allowed video frame and padding at the clip start when insufficient history is available. The head reads tokens for seconds $t-1$ and $t$, while the encoder can use earlier observations within that segment. Replacing every frame after the cutoff leaves the extracted features bit-identical.
\item \textbf{Motus.} We use the publicly released Motus checkpoint. Its mixture-of-transformers combines a Wan2.2-5B video expert, a vision-language expert, and an action expert, and this baseline reads the video expert. The vision-language expert has identical weights to public Qwen3-VL-2B and is evaluated separately in the Qwen3-VL row. After encoding with the Wan2.2 video autoencoder, the conditioning frame remains clean and the following frames are noised. We run one forward pass through the full mixture-of-transformers, and the action stream remains pure noise, so no action information is supplied. Because the video expert attends across its entire chunk, we construct a separate native chunk for each forecast cutoff $t$, which ends at or before the last allowed video frame and covers observations from both seconds $t-1$ and $t$. Replacing every frame after the cutoff leaves the extracted features bit-identical.
\item \textbf{Qwen3-VL, InternVL3.5, and V-JEPA.} The two vision-language models, Qwen3-VL-2B and InternVL3.5-2B~\citep{wang2025internvl35}, are read through their language models. Visual processing in the VLMs is confined to short, non-overlapping frame groups and their language models are causal, while V-JEPA encodes each second independently. For InternVL3.5, validation selects layer 11 with per-player attention.
\end{itemize}

\begin{table}[!htb]
\centering
\caption{Video input of each frozen video baseline, and the layer and readout selected on validation for forecasting.}
\label{tab:video-inputs}
\tablefont
\begin{tabularx}{\linewidth}{@{}L{76pt}YL{46pt}YL{66pt}@{}}
\toprule
Model & Frames & Resolution & Other settings & Forecasting readout \\
\midrule
Cosmos-Predict2.5-2B & Consecutive 93-frame segments at 16\,fps & $480\times832$ & VAE latents noised at $t=0.5$, one denoising step, blocks 11, 15, 19, and 23 of 28 compared & Block 11, mean pooling \\
Motus (Wan2.2-5B video) & 1.6\,s chunks of one conditioning frame and eight frames at 5\,Hz & $352\times640$ & Noise level $\sigma=0.5$, layers 9, 14, 19, and 24 of 30 compared & Layer 9, mean pooling \\
Qwen3-VL-2B & 64 frames at 4\,fps, with timestamps & $640\times352$ & Video precedes text & Layer 15, per-player attention \\
InternVL2.5 (InternViT) & One frame per second & $448\times448$ & Bicubic resizing, ImageNet normalization & Not used \\
V-JEPA~2.1 ViT-B & Four-frame, one-second windows & $384\times384$ & None & Block 12, per-player attention \\
\bottomrule
\end{tabularx}
\end{table}

\begin{table}[!htb]
\centering
\caption{Readers fitted on frozen video features.}
\label{tab:video-readers}
\tablefont
\begin{tabularx}{\linewidth}{@{}lYYY@{}}
\toprule
Setting & Classification on pooled features & Classification on native features & Forecasting \\
\midrule
Backbones & Cosmos, Motus, Qwen3-VL & InternVL2.5, public V-JEPA~2.1 & All five video baselines \\
Tokens per second & 72 & 1,024 for InternViT, 1,152 for V-JEPA & 72, from the last two observed seconds \\
Reader & Linear projection to width 768, then an attentive reader with task queries & Three 16-head self-attention blocks, learned-query cross-attention, and an MLP & Linear projection to width 512, then mean pooling or per-player cross-attention and a two-layer MLP \\
Epochs & 30 & 20 & 20 \\
Learning rate & $10^{-3}$ & $10^{-4}$ & $10^{-3}$ or $3\times10^{-3}$, cosine schedule \\
Other settings & Class-weighted cross-entropy, AdamW, weight decay $10^{-4}$, batch size 256, gradient norm cap 5 & Weight decay 0.8 for InternViT and 0.1 for V-JEPA, batch size 16 & Squared offset error, AdamW \\
Selected on validation & Feature layer among four candidates & Configuration and fitted state & Feature layer, readout, and learning rate \\
\bottomrule
\end{tabularx}
\end{table}

\subsection{Retrieval baselines}
\label{app:retrieval-baselines}
The retrieval baselines use the similarity rubric of Appendix~\ref{app:retrieval} and the ranking metrics of Appendix~\ref{app:retrieval-reader} (Table~\ref{tab:retrieval-baselines}).
\begin{itemize}
\item \textbf{Raw tracking with late interaction.} We train the reader of Appendix~\ref{app:retrieval-reader} on each player's raw tracking in the window, which is ten frames of seven kinematic features, with the same rubric pairs, training budget, and validation selection.
\item \textbf{Chalkboarding.} We re-implement Chalkboarding~\citep{sha2016chalkboarding} using role-aligned trajectories. Gaussian role templates are fitted on training plays through alternating Hungarian assignment and Gaussian refitting. Frame-level assignments are combined over the observed window, with vote collisions resolved by Hungarian assignment on vote counts. Ranking uses the Euclidean distance between role-aligned trajectories and takes the smaller distance to the original and mirrored database play, and search is exhaustive.
\item \textbf{play2vec.} We reproduce play2vec~\citep{wang2019play2vec} by porting the released implementation to PyTorch. Tracking segments become occupancy grids, and segments merge into vocabulary entries by Jaccard overlap. One corrupted copy perturbs a share of positions with Gaussian noise. Segment embeddings are trained with sampled-softmax skip-gram, and an LSTM encoder-decoder then reconstructs clean token sequences. The top-layer encoder cell state is the play embedding, and retrieval uses Euclidean distance with mirror minimization. Validation nDCG@10 selects the reader epoch separately for offense and defense.
\end{itemize}

\begin{table}[!htb]
\centering
\caption{Settings of the Chalkboarding and play2vec baselines.}
\label{tab:retrieval-baselines}
\tablefont
\begin{tabularx}{\linewidth}{@{}llY@{}}
\toprule
Baseline & Setting & Value \\
\midrule
Chalkboarding & Role templates & Eleven roles, using each side's eleven players \\
 & Observed window & Three post-snap seconds for defense, five for offense, selected on validation \\
\addlinespace
play2vec & Segments & Ten frames, occupancy grids with 3-meter cells \\
 & Vocabulary & Segments merge at a Jaccard threshold of 0.3 \\
 & Corrupted copy & 20\% of positions perturbed with Gaussian noise of standard deviation 1 meter \\
 & Skip-gram & 20 epochs \\
 & Encoder-decoder & Two-layer LSTM, ten epochs, Adam, value clipping at 5 \\
\bottomrule
\end{tabularx}
\end{table}

\subsection{Reference predictors}
\label{app:reference-predictors}
The remaining baselines are the majority class, constant velocity, and random ranking. For each classification task, the majority-class baseline predicts the most frequent class in the training set for every evaluation play. The constant-velocity baseline extrapolates each player's last observed position with its last observed velocity. It has no trainable parameters and is evaluated with the coordinate RMSE of Appendix~\ref{app:forecasting}, excluding the ball, and the same extrapolation is continued for later seconds. Random ranking reports the analytic expectation under a uniformly random ordering of database plays.

\FloatBarrier
\section{Additional results}
\label{app:additional-results}
\setcounter{table}{0}
\renewcommand{\thetable}{D\arabic{table}}
\renewcommand{\theHtable}{D\arabic{table}}
In this section, we report additional results that support the comparisons of Section~\ref{sec:experiments}.

\subsection{Classification with a frozen representation and across seeds}
\label{app:pretraining-seeds}
\label{app:lightly-tuned-seeds}
\label{app:classification}
NFL-World's play classification results hold with a frozen representation and across seeds (Table~\ref{tab:lightly-tuned-three-seed}). With the whole model frozen and only the attentive reader trained, NFL-World still outperforms all baselines, including BDB, the strongest one. In these frozen rows, no NFL-World parameter is updated. We train only the attentive reader, with the reader recipe of the frozen baselines (Table~\ref{tab:tracking-baselines}), and we vary the reader seed while the pretrained model stays fixed.

Under our lightly tuned recipe, NFL-World improves over the tracking-only model across three pretraining seeds, and the 95\% interval of the paired gain excludes zero. In these rows, we start from three pretrained checkpoints, seed~0 from the main experiments and two additional pretraining runs with different seeds. For each checkpoint, we fit the classifier as in Appendix~\ref{app:classification-reader}, for both NFL-World and its tracking-only model. The interval is a Student $t$ interval over the three paired differences.

\begin{table}[!htb]
\centering
\caption{Classification with a frozen representation and across seeds. The weighted overall score (\%) is given as mean $\pm$ standard deviation, and the last row is the paired gain in percentage points with its 95\% interval.}
\label{tab:lightly-tuned-three-seed}
\label{tab:frozen-reader}
\tablefont
\begin{tabular}{@{}lllr@{}}
\toprule
Representation & Model & Seeds & Overall \\
\midrule
Frozen & BDB & 5 reader seeds & $81.72\pm0.42$ \\
Frozen & NFL-World & 5 reader seeds & $82.24\pm0.37$ \\
\midrule
Lightly tuned & Tracking only & 3 pretraining seeds & $82.73\pm0.14$ \\
Lightly tuned & NFL-World & 3 pretraining seeds & $83.40\pm0.34$ \\
Lightly tuned & NFL-World $-$ tracking only & Paired & $+0.68$ $[0.19, 1.16]$ \\
\bottomrule
\end{tabular}
\end{table}

\subsection{Fusion against the tracking-only model across reader seeds}
\label{app:rollout-control}
\label{app:modality-seeds}
Fusion keeps its advantage over the tracking-only model across five reader seeds (Table~\ref{tab:rollout-five-seed}).
\begin{itemize}
\item \textbf{Fusion is ahead in defensive retrieval.} We compare the defensive nDCG@10 of the two models over the same five reader seeds.
\item \textbf{Fusion is ahead in rollout from three seconds onward.} Each model is chained autoregressively with its own coordinate reader, following Appendix~\ref{app:forecasting}. Fusion is worse at one second and has an interval spanning zero at two seconds.
\item \textbf{Nulling the observed video increases the rollout error at every horizon.} Each 95\% interval excludes zero. In this control, each pair uses the same fusion checkpoint and coordinate reader. We replace only the video tokens in the observed prefix by the learned null token and refit nothing. Video slots after the cutoff are null in both conditions, and only tracking is rolled forward.
\end{itemize}
All intervals use the paired bootstrap of Appendix~\ref{app:intervals}.

\begin{table}[!htb]
\centering
\caption{Fusion against the tracking-only model and the video-nulled control over five reader seeds, with 95\% paired game-bootstrap intervals. (a) Defensive retrieval. (b) Rollout RMSE differences in yards, where negative values favor fusion. The video-nulled control keeps the fusion model and reader fixed within each pair.}
\label{tab:rollout-five-seed}
\begingroup
\tablefont
\panelheading{(a) Defensive nDCG@10}
\begin{tabularx}{\linewidth}{@{}*{4}{>{\centering\arraybackslash}X}@{}}
\toprule
Fusion & Tracking only & Difference & 95\% interval \\
\midrule
.516 & .493 & $+.023$ & $[+.009, +.038]$ \\
\bottomrule
\end{tabularx}
\par\vspace{2pt}
\panelheading{(b) Rollout RMSE differences}
\begin{tabularx}{\linewidth}{@{}l*{4}{>{\centering\arraybackslash}X}@{}}
\toprule
 & \multicolumn{2}{c}{Fusion $-$ tracking only} & \multicolumn{2}{c}{Fusion $-$ video nulled} \\
\cmidrule(lr){2-3}\cmidrule(lr){4-5}
Horizon & Difference & 95\% interval & Difference & 95\% interval \\
\midrule
1 s & $+.0074$ & $[+.0069, +.0079]$ & $-.0015$ & $[-.0018, -.0011]$ \\
2 s & $-.0001$ & $[-.0036, +.0022]$ & $-.0035$ & $[-.0044, -.0025]$ \\
3 s & $-.0485$ & $[-.0642, -.0392]$ & $-.0049$ & $[-.0069, -.0032]$ \\
4 s & $-.1169$ & $[-.1528, -.0935]$ & $-.0061$ & $[-.0099, -.0032]$ \\
5 s & $-.2050$ & $[-.2668, -.1644]$ & $-.0062$ & $[-.0111, -.0018]$ \\
\bottomrule
\end{tabularx}
\endgroup
\end{table}

\subsection{Token budget and forecasting}
\label{app:compression}
Next-second forecasting depends on keeping one tracking token per entity, and it is not affected by video compression (Table~\ref{tab:compression-tracking}). The comparison varies the tracking budget with one video token and uses the entity-slot coordinate reader of Appendix~\ref{app:forecasting}. With one tracking token per entity, we also replace the single video token by the native video tokens. These are the next-second forecasting results discussed in the main text.

\begin{table}[!htb]
\centering
\caption{Token budgets and next-second coordinate RMSE in yards.}
\label{tab:compression-tracking}
\tablefont
\begin{tabular}{@{}rrr@{}}
\toprule
Tracking tokens & Video tokens & RMSE \\
\midrule
1 & 1 & .2775 \\
4 & 1 & .2805 \\
8 & 1 & .2860 \\
23 & 1 & .1685 \\
23 & 1,152 & .1691 \\
\bottomrule
\end{tabular}
\end{table}

\subsection{Evaluation on Football-U}
\label{app:football-u}
NFL-World's frozen representation transfers to Football-U, a public dataset of NFL tracking from the 2017 season without video (Table~\ref{tab:football-u}). With only a one-second reader fitted on Football-U, it has lower error than both constant velocity and the released Sports-Traj checkpoint~\citep{xu2025sportstraj}.

\begin{table}[!htb]
\centering
\caption{Forecasting on the full Football-U test set (2,624 sequences with 22 players). All methods observe three seconds. Coordinate RMSE is in yards, and lower is better. NFL-World's representation is frozen, and only its one-second reader is fitted on Football-U. The released Sports-Traj checkpoint reproduces the published Football-U result (minADE$_{20}$ 3.55).}
\label{tab:football-u}
\tablefont
\begin{tabular}{@{}lrr@{}}
\toprule
Model & 1 s & 2 s \\
\midrule
Constant velocity & .563 & 2.369 \\
Sports-Traj (released checkpoint) & 3.148 & 4.014 \\
NFL-World & .341 & 1.281 \\
\bottomrule
\end{tabular}
\end{table}

We evaluate NFL-World pretrained on our data, and its inputs use only Football-U's positional tracking, as follows.
\begin{itemize}
\item Velocity, speed, direction, and acceleration are computed from consecutive positions.
\item Team assignments follow the dataset's agent order.
\item The snap is the ball's first motion.
\item The offense is the team of the player nearest the ball at that time.
\item Video slots contain the learned null token.
\end{itemize}
We fit only the one-second coordinate reader, on Football-U's training sequences, and obtain two-second predictions by autoregressive rollout with the same reader (Appendix~\ref{app:forecasting}). Sports-Traj uses its released Football-U checkpoint. Both models observe three seconds and predict the next two seconds.

\FloatBarrier
\section{Analysis details}
\label{app:analysis}
\label{app:robustness}
\setcounter{table}{0}
\renewcommand{\thetable}{E\arabic{table}}
\renewcommand{\theHtable}{E\arabic{table}}
In this section, we specify the model variants and measurements behind the analyses of RQ2 to RQ5. Representation training follows Appendix~\ref{app:method}, and readers follow Appendix~\ref{app:evaluation}.

\subsection{Fusion designs and training variants}
\label{app:fusion-designs}
\label{app:training-stability}
All fusion designs in Figure~\ref{fig:robustness}a build on the same pretrained modality representations and differ in the fusion mechanism. Classification fitting follows Appendix~\ref{app:classification-reader}.

\begin{itemize}
\item \textbf{Interleaved fusion.} The reference follows Appendix~\ref{app:fusion-training}. The tracking block predicts current video, and the video-conditioned block predicts next-window tracking.
\item \textbf{Joint prediction.} Tracking and video tokens from the same window attend to one another and to earlier windows, and separate heads predict both next-window modality blocks.
\item \textbf{Gated cross-attention.} The Flamingo-style pathway~\citep{alayrac2022flamingo} introduces video through gated residual cross-attention, $s'=s+\tanh(\alpha)\operatorname{CrossAttn}(s,z^v)$, followed by a gated feed-forward update. The reported cross-attention coefficient $\tanh\alpha$ is near zero (Figure~\ref{fig:robustness}a), indicating a small residual contribution through that gate.
\item \textbf{Late concatenation.} Projected modality tokens are concatenated and passed directly to the attentive reader, bypassing the fusion transformer.
\end{itemize}

Removing video-target prediction sets its loss weight to zero while retaining both input streams, and removing modality dropout always supplies both streams. In the dropout comparison, both variants receive both inputs during evaluation, so the only intervention is dropout during training. These variants train fusion for 50 epochs.

From-scratch training jointly optimizes the tracking and video pathways, including the compressors and the fusion pathway, without first learning separate modality representations. Tracking is randomly initialized, and video starts from the public pretrained encoder. The run uses an ungated cross-attention fusion pathway and predicts a next fused-state target from EMA copies of the complete target-producing pathway, whereas the staged recipe predicts fixed modality targets. This is the from-scratch experiment shown in Figure~\ref{fig:robustness}c.

\subsection{Predictive diagnostics}
\label{app:predictive-diagnostics}
The predictive diagnostics measure latent losses directly. Figure~\ref{fig:robustness}b measures video-prediction loss under tracking-only, video-only, and combined inputs, and it uses the same trained predictor under all three input conditions.

We measure predictive skill against a copy baseline, which repeats the preceding window's target. We evaluate it on the same valid target positions and with the same loss as the learned predictor, and define $r_{\mathrm{copy}}=\mathcal L_{\mathrm{pred}}/\mathcal L_{\mathrm{copy}}$. Figure~\ref{fig:robustness}c plots the mean of the logged prediction-to-copying loss ratios within each epoch. In this from-scratch training trajectory, the ratio settles around one after an initial decline, indicating no sustained improvement over copying. Figure~\ref{fig:why-compression}c uses the same baseline definition within each video-target space and reports $100(1-r_{\mathrm{copy}})$, where zero means the same loss as copying and positive values mean lower loss. These copy comparisons use training losses.

\subsection{Modality contribution}
\label{app:modality}
We compare full fusion with two counterparts, the video-nulled model and the tracking-only model.
\begin{itemize}
\item \textbf{Full fusion.} It uses both observed modalities.
\item \textbf{Video-nulled model.} It is the same pretrained fusion model with every video input token replaced by its learned null token throughout the play. Classification and retrieval fit separate readers for this input condition under the same task-specific protocols, and for retrieval, video is nulled during reader fitting, database construction, and query evaluation.
\item \textbf{Tracking-only model.} It is the pretrained tracking model that supplies tracking features to the corresponding fusion model, and its downstream reader is fitted without video or fusion.
\end{itemize}
The multi-seed results and the rollout control are in Appendices~\ref{app:pretraining-seeds} and~\ref{app:rollout-control}.

\subsection{Compression configurations and diagnostics}
\label{app:compression-mechanism}
The compression comparison changes one token budget at a time. For classification, we vary the tracking budget with one video token and the video budget with one tracking token per entity, at the budgets shown in Figure~\ref{fig:why-compression}a. Retrieval varies the video budget with one tracking token per entity. Modality predictors are fitted for the corresponding configurations before 50 epochs of fusion training and fresh downstream reader fitting. The entity-token configuration bypasses the tracking compressor, and the configuration with the native video tokens bypasses video compression. Classification fitting follows Appendix~\ref{app:classification-reader}, including adaptation of any active compressors.

Figure~\ref{fig:why-compression}c uses the copy-loss reduction of Appendix~\ref{app:predictive-diagnostics}, with each model compared with copying in its own video-target space. Figure~\ref{fig:why-compression}d measures variation among valid fused-state rows from the test split for the one-token configuration and the entity-token configuration, where each row is a fused state at a valid token position. The effective-rank diagnostic~\citep{roy2007effectiverank} centers valid state rows feature-wise, normalizes the singular values of a 4,096-row matrix, and takes the exponential of their entropy. It summarizes how broadly variation is distributed across feature directions, so concentration in a few directions gives a lower value, while equal singular values across $r$ directions give $r$. The accompanying feature-spread statistic averages the per-feature standard deviation over valid rows. Rank describes the distribution of variation, and standard deviation describes its magnitude.

\subsection{Training computation}
\label{app:compute}
Table~\ref{tab:compute-stages} gives the training cost of each NFL-World stage, which is the source of the reductions reported in RQ4 and of our points in Figure~\ref{fig:scaling}a. We count the dense matrix products and convolutions needed to train on one reference play of twelve one-second windows, forward and backward, including the EMA target passes. NFL-World trains on cached features of the frozen video encoder, so that encoder and the downstream readers are outside the count. For BDB and STT we count the complete models with their own objectives. For InternVL2.5 and Cosmos we estimate one update of the full backbone from its layer shapes, and their scores use frozen features. These estimated updates cost approximately $99\times$ and $22{,}000\times$ as much as the video-compressor stage, respectively.

\begin{table}[!htb]
\centering
\caption{Training computation per reference play for each NFL-World stage, in GFLOPs, with two FLOPs per multiply-add.}
\label{tab:compute-stages}
\tablefont
\begin{tabularx}{\linewidth}{@{}>{\hsize=.84\hsize}Y>{\hsize=1.16\hsize}Yrr@{}}
\toprule
Stage & What is counted & Tokens per play & GFLOPs \\
\midrule
Tracking (``Ours: tracking'') & Encoder, one-token compressor, predictor, EMA target forward & & 13.06 \\
Video compressor & Compressor, projection, predictor, EMA compressor & & 263.20 \\
Fusion, compressed & Input adapters, fusion transformer, prediction heads & 24 & 2.81 \\
All three stages (``Ours: compressed'') & One pass through each stage & & 279.07 \\
\midrule
Fusion, uncompressed (``Ours: uncompressed'') & Input adapters, fusion transformer, prediction heads & 14,100 & 9,084.89 \\
\bottomrule
\end{tabularx}
\end{table}

\subsection{Data and model scaling}
\label{app:scaling}
The scaling sweep crosses three training-data fractions with three fusion widths, and every cell repeats the full staged protocol (Figure~\ref{fig:scaling}b). We use one token per modality per second throughout. In each cell, the corresponding data subset supplies modality representation learning, fusion training, and downstream reader fitting. Modality representations are frozen during fusion training, and the validation and test splits stay fixed across the sweep. Every fusion fit is followed by the reader fitting and validation selection of Appendix~\ref{app:evaluation}. Fusion depth and attention-head dimension stay fixed, with 4, 8, and 12 heads at the three widths.

We use a $\mu$P-style width-dependent parameterization~\citep{yang2021mup} with reference width $d_0=512$. The learning rate for hidden and output matrices is $\eta(d)=\eta(d_0)d_0/d$, and output-head initialization is multiplied by $\sqrt{d_0/d}$. Input adapters, embeddings, normalization parameters, and biases retain their base learning rates. This rule is applied within the same warmup and cosine schedule used for the reference-width model.

Reported GFLOPs count fusion training only, over all 50 fusion-training epochs, excluding modality pretraining, football-specific video adaptation, downstream readers, and evaluation. Figure~\ref{fig:scaling}b places each measured configuration at its total fusion-training compute and classification score. A point is dominated when another measured configuration achieves at least its score with no more compute, improving strictly on at least one of those quantities. The dashed line connects the remaining, nondominated points in increasing compute order, and it summarizes the tradeoff between compute and performance among the nine measured configurations.

\end{document}